\documentclass[11pt]{article}
\usepackage[preprint]{acl}
\usepackage{times}
\usepackage{latexsym}
\usepackage[T1]{fontenc}
\usepackage[utf8]{inputenc}
\usepackage{microtype}
\usepackage{inconsolata}
\usepackage{graphicx}
\usepackage{amsmath,booktabs,array,tabularx}
\newcounter{prompt}[section]
\renewcommand{\theprompt}{\thesection.\arabic{prompt}}
\newcounter{study}
\title{Context or Mini-Labels? The Utility and Limits of Unlabeled Text in LLM Classification}
\author{Yong Guo \\
  School of Humanities, University of Chinese Academy of Sciences, Beijing, China}
\hypersetup{pdfauthor={Yong Guo},pdftitle={Context or Mini-Labels? The Utility and Limits of Unlabeled Text in LLM Classification}}
\begin{document}
\maketitle

\begin{abstract}
Large language models (LLMs) can use unlabeled text as natural language context for classification without updating their parameters. Motivated by the role of context in social science research, we examine whether unlabeled texts from the same corpus improve classification across three datasets, three LLMs, and three retrieval depths. Of the 81 metric comparisons in the main experiment, 21 yielded 95\% paired bootstrap intervals entirely above zero, all for the small model. The effect of retrieving more texts varied by task. Across datasets, semantic neighbors shared the target label more often than expected under independence. In seven of the nine model--dataset combinations, label agreement showed a clear positive association with classification correctness. Semantic similarity showed no such association in any combination. Adding context clearly strengthened the association with label agreement in only one combination. These findings suggest that the value of unlabeled text for classification may lie in the implicit labels it conveys. An LLM's ability to process natural language directly does not guarantee that this information will improve classification.
\end{abstract}

Keywords: unlabeled text, large language models, in-context learning, context

\section{Introduction}\label{sec1}

Content analysis in the social sciences has long emphasized the role of context in interpreting texts. Information may reside both in the text being coded and in relationships among texts \citep{fairclough1992,krippendorff2018}. In grounded theory, for example, the constant comparative method helps researchers identify categories and their properties by comparing incidents across materials \citep{glaser1965}. Human coders can gradually become familiar with a corpus as they read it. Researchers who switch to LLMs may lose this familiarity \citep{tornberg2024,dunivin2025,ronaghi2026} or lose sight of the broader discursive context \citep{henriksen2026,stolwijk2026}. Social scientists still commonly process one text per request \citep{pipal2026}. When a model receives only a coding manual and a target text, could other texts from the same corpus provide useful context for classification?

This question echoes a long-standing debate in machine learning about the value of unlabeled data for classification. Although unlabeled data do not explicitly identify class membership, their distribution and structure may convey information about the target classes \citep{nigam2000,vanengelen2020}. LLMs can use this information as natural language context without updating their parameters. Studies of in-context learning have shown that unlabeled texts can contribute to classification \citep{min2022,lyu2023,santra2025,chen2026}. What these texts contribute in their own right and when they help remain open questions.

We retrieve unlabeled texts from the same corpus by semantic similarity and conduct an exploratory study of their utility across three datasets, three LLMs, and three retrieval depths. We find positive associations with classification correctness more often for label agreement than for semantic similarity. This pattern suggests that unlabeled context may help classification through the implicit labels it conveys. Yet even when the retrieved texts exhibit class-related structure, adding them does not consistently improve performance. The gains vary across models. Individual cases also suggest that additional texts may change how models interpret linguistic cues, weigh elements of the content, and apply rating scales. They may inform a judgment or interfere with it. These findings offer a new perspective on the relationship between context and labels.

\section{Literature Review}\label{sec2}

\textbf{The starting point.} Both the Cambridge English Dictionary and the Oxford Advanced Learner's Dictionary define context in terms of surrounding language that helps readers interpret words or phrases and circumstances that help them understand a situation. Following \citet{santra2025}, we use context broadly to include both labeled examples and unlabeled retrieved texts. \citet{min2022} distinguish four components of in-context demonstrations, namely input--label mappings, the distribution of input texts, the label space, and the format of input--label pairs. The text and its accompanying label need not serve the same function. Our starting point is therefore to distinguish the information in the text itself from the contribution of the attached label. We use unlabeled text to refer to text supplied without human-assigned class labels during retrieval and inference.

\textbf{Unlabeled data in machine learning.} In traditional semi-supervised learning, unlabeled data provide no explicit mapping from inputs to classes, but their distribution and structure may still inform classification. \citet{nigam2000} illustrate this point with text classification. Suppose we know that a word is associated with a particular class. If unlabeled texts show that another word frequently co-occurs with it, the second word may help identify other texts in that class. Both the smoothness and cluster assumptions relate similarity among data points to class membership \citep{vanengelen2020}. In LLM-based content analysis, researchers may therefore be able to use relationships among texts to inform a coding decision without first coding the other texts. How much this helps may depend both on the structure of the data and on how the learning method uses that structure \citep{nigam2000,cozman2003,bendavid2008}. This question remains underexplored when the data are supplied as natural language context.

\textbf{Recent work.} LLMs can use unlabeled data for classification through natural language context without updating their parameters. Theoretical work shows that Transformers can use unlabeled inputs in context under specific conditions \citep{li2025,liu2025}, linking traditional semi-supervised learning to in-context learning. In natural language classification, \citet{min2022} removed demonstration labels to examine the contribution of the input texts. \citet{lyu2023} retrieved relevant texts from an external corpus of raw text and compared using them directly with organizing them into pseudo-demonstrations. \citet{santra2025} also retrieved unlabeled texts from an external corpus and found that their utility differed between fact-checking and sentiment classification. These studies focus primarily on the contributions of individual components of the context. They pay less attention to relationships among unlabeled texts and the value of those relationships for classification. A related line of work examines batch coding, in which a single request asks a model to classify multiple texts \citep{cheng2023,gunes2026,pipal2026}. \citet{chen2026} clustered target texts to examine whether semantic homogeneity could aid classification without explicit demonstration labels. In autoregressive batch coding, however, earlier predictions may become part of the context for subsequent decisions. This makes it difficult to separate the information in the unlabeled texts from the contribution of model-generated labels.

In sum, research on in-context learning has devoted relatively little attention to the information that unlabeled texts provide in their own right. We revisit the long-standing machine learning question of what information unlabeled data provide, this time in a setting where LLMs use natural language context directly. We ask two research questions.

\textbf{RQ1.} Can unlabeled texts from the same corpus improve LLM classification when supplied as context, and how does their utility vary?

\textbf{RQ2.} What class-related structure do the retrieved texts exhibit, and how does it relate to classification performance and the utility of context?

\section{Research Design}\label{sec3}

\subsection{Datasets}\label{sec3.1}

\citet{potter1999} distinguish three types of content according to where meaning resides: manifest content, latent pattern content, and latent projective content. Because classification tasks differ in how much they depend on context, we selected three representative datasets, each emphasizing one of these content types.

\begin{table*}[!tp]
\centering\small
\setlength{\tabcolsep}{2pt}
\begin{tabularx}{\linewidth}{@{}l l X r@{}}
\toprule
Dataset & Content type & Coding task & Evaluation items \\
\midrule
BioScope & Manifest & Identify cues to speculation & 1,760 \\
CCC & Latent pattern & Classify protest actions & 1,009 \\
D3CODE & Latent projective & Classify offensiveness & 667 \\
\bottomrule
\end{tabularx}
\caption{Datasets and coding tasks}\label{Table1}
\end{table*}

For BioScope \citep{vincze2008}, we use the original annotations to determine whether sentences from academic titles and abstracts contain cues to speculation. Identification relies mainly on specific words or phrases. For CCC \citep{halterman2026}, coders use a coding manual to classify protest events described in news reports, weighing the form of action, its target, and its purpose. D3CODE \citep{davani2024} draws on ratings of the offensiveness of online comments by coders from different cultural backgrounds. These ratings depend primarily on the coders' subjective perceptions.

\subsection{Models}\label{sec3.2}

We selected Qwen2.5-7B-Instruct, Qwen3-30B-A3B-Instruct-2507, and DeepSeek-V3.2 as the small, medium, and frontier models, respectively. We accessed all three through the SiliconFlow API with temperature=0, top\_p=1, seed=42, and max\_tokens=20. We did not use thinking mode.

\subsection{Experimental Conditions}\label{sec3.3}

To avoid potential effects of prior classification decisions, we ask the model to classify only the target text. Following the emphasis in traditional semi-supervised learning on the information in the task data themselves \citep{nigam2000,vanengelen2020}, we retrieve reference texts only from the same task corpus. We embed texts with BGE-M3 and supply the k texts with the highest cosine similarity to the target as additional context. We use no human-assigned reference labels during retrieval or inference. We retrieve from the training set and evaluate on the development set. We compare a baseline with no additional context (k = 0) with three retrieval conditions (k = 3, 5, 10). Because performance may depend on how models interpret supplementary material and its purpose \citep{shi2023}, we also vary the prompt structure and the instructions for using context in a follow-up experiment.

\subsection{Evaluation Metrics and Analysis}\label{sec3.4}

For RQ1, we report weighted F1 to account for class frequencies, Cohen's $\kappa$ to measure coding agreement beyond chance, and macro-F1 to give equal weight to each included class. For CCC, macro-F1 includes only PROTEST, RALLY, MARCH, and DEMONSTRATION. We use 500 paired bootstrap resamples to compute 95\% percentile intervals for the difference in each metric between each retrieval condition and its baseline. The main experiment comprises 36 conditions and 81 metric comparisons. Across both prompt versions, there are 72 conditions and 162 comparisons.

For RQ2, we analyze the original human labels of the retrieved texts post hoc. We first compute the proportion of semantic neighbors that share the target's label. We measure excess label agreement relative to the agreement expected under independence given the two marginal label distributions. We then stratify by gold label and retrieval depth and separately estimate the linear associations of classification correctness with label agreement and with mean semantic similarity. We compare associations before and after adding context to assess the predictive value of class structure and its relationship to the actual utility of context.

\section{Results}\label{sec4}

\subsection{Classification Utility of Unlabeled Text}\label{sec4.1}

\subsubsection{Unlabeled text improves classification in some conditions}\label{sec4.1.1}

\begin{figure*}[!tp]\centering\includegraphics[width=\textwidth]{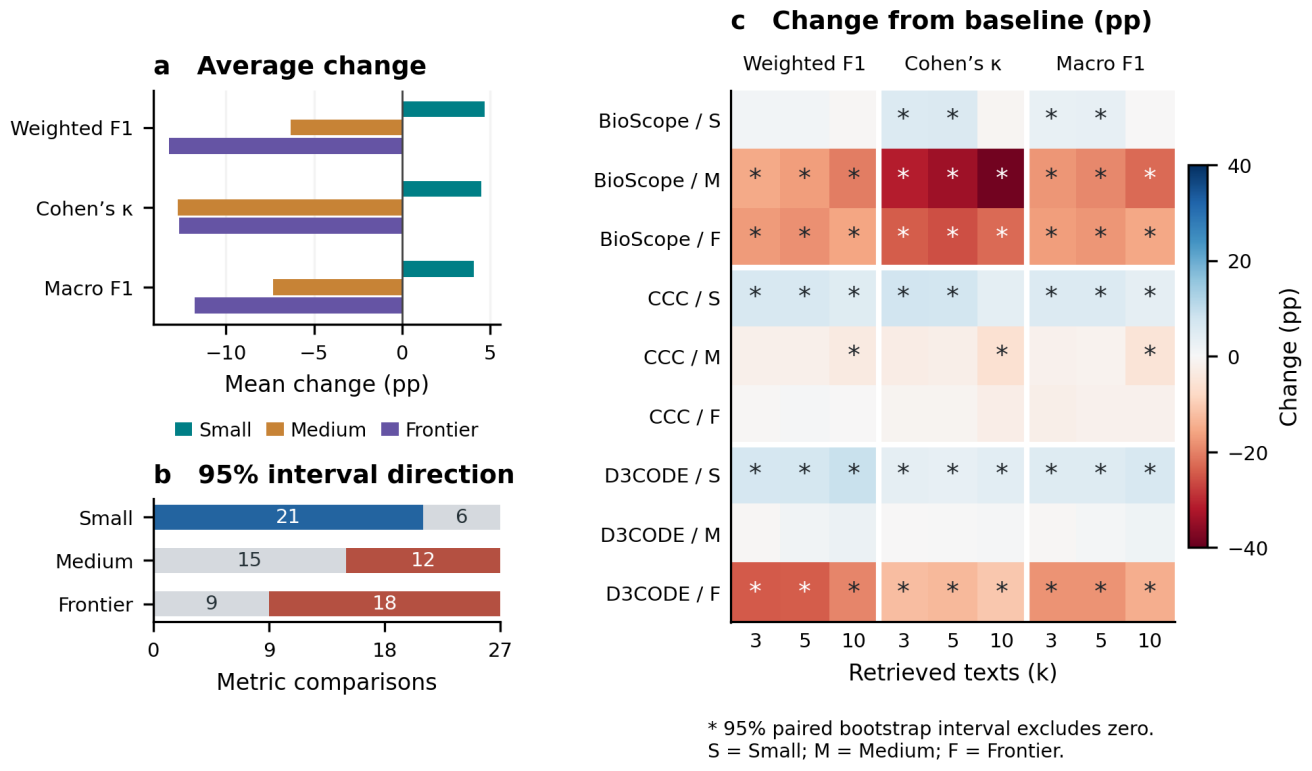}\caption{Changes in classification performance across models after adding unlabeled texts}\label{Figure1}\end{figure*}

Figure~\ref{Figure1} shows how performance under the original prompt changed relative to the corresponding baseline in each retrieval condition. The 27 comparisons with baseline yielded 81 differences across weighted F1, Cohen's $\kappa$, and macro-F1. Of these, 31 were positive and 50 were negative. The 95\% paired bootstrap intervals lay entirely above zero in 21 cases, included zero in 30, and lay entirely below zero in 30. The distribution of intervals was similar across the three metrics. Unlabeled texts from the same corpus can thus improve classification when supplied as context, but the gains are not universal.

\subsubsection{Gains generally decline with model size}\label{sec4.1.2}

The utility of unlabeled text varied considerably across models. Averaged over the three datasets and three retrieval depths, the small model gained 0.0470 in weighted F1, 0.0450 in Cohen's $\kappa$, and 0.0409 in macro-F1. For both the medium and frontier models, mean changes were negative across all three metrics. The small, medium, and frontier models recorded 24, 6, and 1 positive differences, respectively. All 21 intervals entirely above zero were for the small model.

We next examined how consistently these differences held across conditions. The small model gained more than both other models in all 27 combinations of dataset, retrieval depth, and metric. The medium model gained more than the frontier model in only 13 combinations. After averaging across datasets, gains declined with model size in 8 of the 9 retrieval depth--metric combinations. The small model's relative advantage was particularly consistent across tasks.

\subsubsection{Gains from retrieving more texts generally increase with the degree of latent content}\label{sec4.1.3}

We next examined how the effect of retrieving more unlabeled texts varied across tasks.

\begin{table}[!tp]
\centering\small
\setlength{\tabcolsep}{2pt}
\begin{tabular*}{\linewidth}{@{\extracolsep{\fill}}lccc@{}}
\toprule
Metric & BioScope & CCC & D3CODE \\
\midrule
Weighted F1 & \ensuremath{-}0.0190 & \ensuremath{-}0.0100 & +0.0330 \\
Cohen's $\kappa$ & \ensuremath{-}0.0392 & \ensuremath{-}0.0275 & +0.0099 \\
Macro-F1 & \ensuremath{-}0.0235 & \ensuremath{-}0.0172 & +0.0225 \\
\bottomrule
\end{tabular*}
\caption{Mean changes in performance as retrieval depth increases from 3 to 10}\label{Table2}
\end{table}

In all 9 model--metric combinations, increasing retrieval depth improved performance on D3CODE, and the change was larger than on either BioScope or CCC. Averaged across models, the changes in all three metrics increased from BioScope to CCC to D3CODE. Thus, across the three tasks emphasizing manifest, latent pattern, and latent projective content, respectively, the mean effect of retrieving more texts went from negative to positive.

\subsection{Semantic and Class Structure in Unlabeled Texts}\label{sec4.2}

The utility of unlabeled texts clearly depends on the conditions under which they are used. Drawing on the emphasis on data structure in traditional semi-supervised learning, we consider one possible explanation. Texts retrieved by semantic similarity may lack class information useful for classification. We examine this possibility using the original human labels of the retrieved texts.

\subsubsection{Semantic neighbors consistently exhibit class-related structure}\label{sec4.2.1}

Table~\ref{Table3} reports excess label agreement at each retrieval depth for all three datasets. This is the difference between observed target--neighbor label agreement and the agreement expected under independence.

\begin{table}[!tp]
\centering\small
\setlength{\tabcolsep}{2pt}
\begin{tabular*}{\linewidth}{@{\extracolsep{\fill}}lccc@{}}
\toprule
Dataset & k = 3 & k = 5 & k = 10 \\
\midrule
BioScope & +5.90 & +5.58 & +5.18 \\
CCC & +11.21 & +10.52 & +10.19 \\
D3CODE & +6.03 & +5.32 & +4.58 \\
\bottomrule
\end{tabular*}
\caption{Excess label agreement by retrieval depth (percentage points)}\label{Table3}
\end{table}

Excess label agreement was positive in all 9 conditions, ranging from 4.58 to 11.21 percentage points. All 95\% bootstrap intervals lay entirely above zero. Thus, semantic similarity retrieval identified texts whose labels were associated with the target label across all three corpora.

As retrieval depth increased, excess label agreement declined on all three datasets, yet classification performance improved on D3CODE. This pattern suggests that the relationship between label agreement and the actual utility of unlabeled context is not straightforward.

\subsubsection{Label agreement predicts classification correctness more consistently}\label{sec4.2.2}

Does the presence of class-related structure imply that it has predictive value for classification? We compare the associations of label agreement and mean semantic similarity with classification correctness.

\begin{figure*}[!tp]\centering\includegraphics[width=\textwidth]{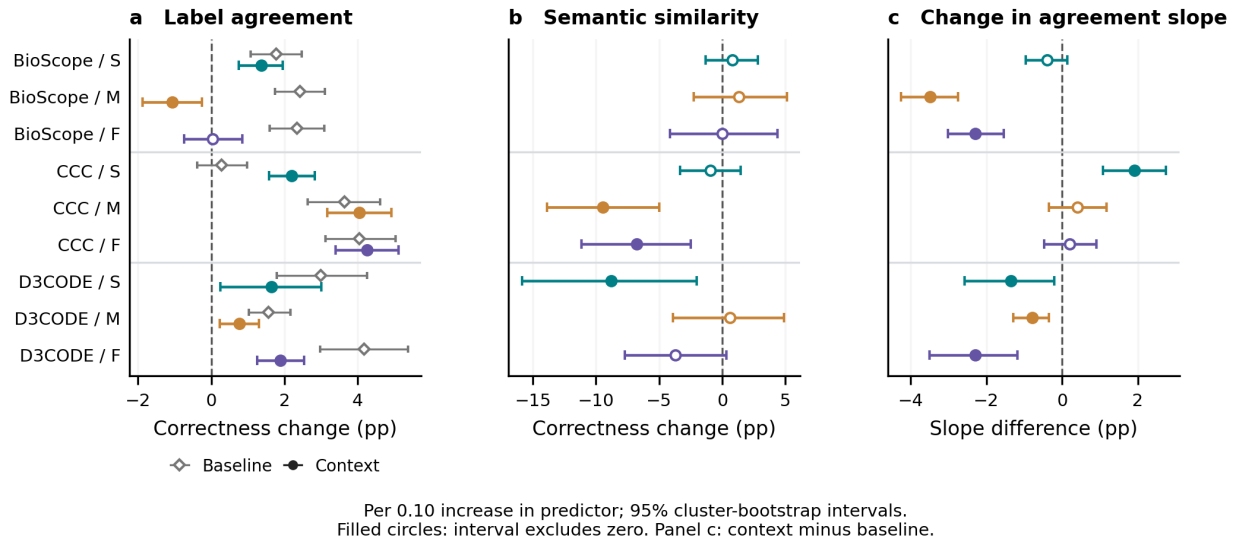}\caption{Associations of label agreement and semantic similarity with classification correctness, and changes in the association with label agreement after adding context}\label{Figure2}\end{figure*}

Across the 9 dataset--model combinations, 8 estimates of the association between label agreement and classification correctness were positive. In 7 cases, the 95\% interval lay entirely above zero. These clear positive associations spanned all three models and all three datasets. In these 7 cases, a 10-percentage-point increase in label agreement was associated with an increase of 0.77 to 4.26 percentage points in the probability of a correct prediction.

When we substituted mean semantic similarity for label agreement, only 4 of the 9 estimates were positive, and none of the 95\% intervals lay entirely above zero. Label agreement among semantic neighbors thus predicted classification correctness more consistently than semantic similarity did.

\subsubsection{Adding context does not consistently strengthen the predictive value of label agreement}\label{sec4.2.3}

An association between label agreement and correctness does not establish that the model used class information from the additional context. The same association may already be present at baseline, before the model sees the retrieved texts.

At baseline, all 9 estimates of the association between label agreement and correctness were positive, and 8 had 95\% intervals entirely above zero. After we added unlabeled texts (Figure~\ref{Figure2}), the estimate increased in only 3 of the 9 combinations. The interval for the difference lay entirely above zero in 1 of these cases. The estimate decreased in the other 6 combinations, with intervals entirely below zero in 5 cases.

The lack of consistent gains therefore cannot be attributed simply to a lack of class information in the retrieved texts. Label agreement among semantic neighbors was broadly predictive of correctness, but presenting those texts as natural language context did not consistently strengthen that association.

\section{Discussion}\label{sec5}

\subsection{The Classification Value of Unlabeled Text: From Explicit to Implicit Labels}\label{sec5.1}

In line with \citet{min2022}, \citet{lyu2023}, and \citet{santra2025}, we find that supplying unlabeled texts from the same corpus as context can improve classification under some conditions, even without additional class labels. Restricting retrieval to the task corpus did not yield consistent gains. Label agreement showed a positive association with classification correctness across more conditions than semantic similarity did. These findings prompt us to reconsider the relationship between unlabeled context and labels.

\citet{sarkar2022} use the term implicit labels for cases in which a text conveys the meaning of a class without naming it. \citet{duan2023} extend this idea to relationships between examples. In their discussion of contrastive learning, they treat similarity relations established from prior knowledge as noisy implicit labels on pairs. The first account concerns class information within a single text. The second concerns class information in relationships between examples. We observe excess label agreement across corpora when we group texts by semantic similarity. This suggests that relationships among texts in context can also be understood in terms of relational implicit labels.

From this perspective, unlabeled text may derive its classification value from the class information that semantic relationships convey rather than from semantic relatedness in general. In our results, label agreement predicts correctness even when the model receives no explicit labels for the reference texts. Viewed through this lens, earlier findings on in-context learning and batch coding suggest a hypothesis worth testing. Whether unlabeled texts inform a classification decision may depend on whether their relationships bear on the particular classes (labels) to be distinguished. Unlabeled texts may thus work through a more indirect and uncertain form of label, a ``mini-label.'' If implicit labels count as labels in their own right, their use is bound to vary across conditions.

\subsection{Variation in the Utility of Unlabeled Context and Possible Explanations}\label{sec5.2}

Traditional machine learning research shows that unlabeled data can substantially improve classification under certain conditions \citep{nigam2000} and that their utility depends on how well the learning method fits the structure of the data \citep{cozman2003,bendavid2008}. Our findings similarly point to systematic variation in the utility of unlabeled data across conditions. Traditional semi-supervised methods exploit relationships in the data through specific model architectures or objective functions. LLMs process natural language material directly, with its many dimensions of information, so the sources of variation may be more complex.

\textbf{Model differences.} The small model consistently showed larger relative gains from context than the other two models. In traditional semi-supervised learning, the marginal value of unlabeled data may decline as more labeled data become available \citep{nigam2000}. \citet{oliver2018} also stress the importance of well-optimized baselines when evaluating unlabeled data. Baseline performance alone, however, cannot fully explain the differences we observed. In a theoretical study, \citet{shi2024} found that smaller Transformers tend to focus on important hidden features, whereas larger Transformers cover more hidden features and may therefore be more susceptible to noise in the context. Changes in our models' predictions illustrate this possibility. On BioScope, all three models predicted speculation more often after receiving context. This shift helped correct underprediction by the small model but exacerbated overprediction by the other two models. On D3CODE, the small and frontier models both overpredicted HIGH at baseline, yet their predictions shifted in opposite directions after context was added.

\textbf{Task differences and retrieval depth.} The effect of retrieving more texts varied systematically across tasks, echoing \citeauthor{pipal2026}'s (\citeyear{pipal2026}) finding that the effect of batch size varies by task. Read in light of \citeauthor{potter1999}'s (\citeyear{potter1999}) distinction among content types, our cases suggest several ways in which context may inform classification. For manifest content, context may affect how models identify linguistic cues. The small model initially missed the speculative expression ``appears to act as a binary switch'' in a BioScope sentence. It correctly identified speculation after seeing reference texts containing expressions such as ``suggesting.'' In another sentence that directly stated a function of NF-kappaB, the small model switched from a correct to an incorrect prediction even though nine of the ten reference texts shared the target label. For latent pattern content, context may affect how models weigh elements of the content. A CCC report described a Labor Day march by hotel workers. The retrieved reports also concerned hotel workers, labor negotiations, and labor rights, but several described picketing or protests. The frontier model changed its correct prediction of MARCH to PROTEST, suggesting that topical overlap may interfere with classification by form of action. For latent projective content, context may help calibrate subjective rating scales. On D3CODE, the small model changed its rating of a comment about horse racing and welfare recipients from HIGH to the correct LOW after seeing other critical or offensive texts. Compared with the first two tasks, tasks that require a relative standard of judgment may benefit from the wider range of reference points that additional texts provide.

On D3CODE, label agreement fell as retrieval depth increased, while performance improved. These opposing trends suggest that informative differences between texts may also aid classification. \citet{bertsch2025} found that the advantage of retrieving labeled demonstrations may diminish as the number of demonstrations increases. \citet{lyu2023} also examined the role of diversity among retrieved texts. The task differences we observed suggest that the appropriate number and class composition of examples may depend on the degree to which the content being coded is latent. This possibility warrants further testing both for unlabeled context and for the retrieval and organization of labeled demonstrations.

\textbf{Prompts and evaluation metrics.} LLM classification performance is sensitive to prompt design \citep{sclar2024,gunes2026}. In our follow-up experiment, revising the prompt structure and specifying how to use the reference texts reduced the small model's mean gains from context but mitigated losses on some metrics for the other two models (see the appendix). This resembles the way traditional semi-supervised methods vary the weight assigned to unlabeled data to change their contribution to classification \citep{nigam2000}. On CCC, we also observed a case in which overall accuracy increased while weighted F1, Cohen's $\kappa$, and macro-F1 declined. Context may therefore affect aggregate results by changing how well models recognize individual classes. Evaluating context requires both well-optimized baselines and attention to multiple metrics and per-class performance. An improvement in one metric need not indicate an overall improvement in classification quality.

Given this variation, researchers still need to compare candidate configurations on a validation set to identify what works best for their task. They can include the use of unlabeled texts in this process of trial and error. Our study cannot establish a universally effective configuration. Small models, datasets with a high degree of latent content, and task-appropriate choices of retrieval depth and prompt may offer starting points for optimization.

\section{Conclusion}\label{sec6}

Texts retrieved from the same corpus by similarity generally exhibit class-related structure. Label agreement predicts classification correctness more consistently than semantic similarity does, yet adding context does not consistently strengthen this association. In practice, unlabeled texts from the same corpus can improve LLM classification when used as context, but the gains are not universal. Relative gains tend to be larger for smaller models. The mean gain from retrieving more texts tends to increase with the degree of latent content, and the effects vary across tasks and metrics. The ability of LLMs to process natural language directly does not guarantee that the predictive value of label agreement will translate into better classification. Our findings provide empirical grounds for reconsidering the relationship between context and labels. They suggest that the potential classification value of unlabeled context may derive primarily from the implicit labels conveyed by relationships among texts rather than from semantic relatedness in general. Future work could explore how to organize and use context in light of model characteristics and task properties.

\section*{Limitations}\label{limitations}

\textbf{Scope of the findings.} We examine variation in the utility of unlabeled context across three datasets emphasizing different content types and three language models of different sizes. The datasets differ in more than content type, and the models differ in more than size. The trends summarize the conditions we studied and do not establish the independent effects of content type or model size.

\textbf{Interpretation of statistical results.} The paired bootstrap intervals reflect uncertainty due to the evaluation sample for a given model and inference configuration. We use multiple metric comparisons to describe the distribution of gains from context and their consistency across conditions, without treating the comparisons as tests of independent statistical hypotheses.

\textbf{Class structure and classification mechanisms.} We distinguish the class-related structure of unlabeled texts, its predictive value for classification, and the actual utility of adding context. An association between label agreement and correctness does not directly establish that the model used class information from its neighbors. We offer implicit labels as one interpretation of our findings. Future work could examine how they operate and how they relate to explicit labels.

\bibliography{references}

\clearpage
\appendix
\counterwithin{table}{section}
\counterwithin{figure}{section}
\counterwithin{equation}{section}
\section*{Appendices}

Appendices~\ref{AppendixA}--\ref{AppendixD} describe the experimental setup and statistical methods. Appendices~\ref{AppendixE}--\ref{AppendixH} report classification results and follow-up analyses. Appendices~\ref{AppendixI}--\ref{AppendixJ} examine class structure and its association with correctness. Appendices~\ref{AppendixK}--\ref{AppendixL} present per-class results and case studies. Appendix~\ref{AppendixM} covers computational resources. The main experiment comprises 36 conditions using the original prompt. The follow-up experiment uses the standardized prompt.

\subsection*{Guide to the Appendices}

\begin{description}
\item[\ref{AppendixA}] Datasets and Preprocessing (§\ref{sec3.1})
\item[\ref{AppendixB}] Models, Retrieval, and Experimental Conditions (§\ref{sec3.2}--\ref{sec3.3})
\item[\ref{AppendixC}] Coding Rules and Prompts (§\ref{sec3.3})
\item[\ref{AppendixD}] Evaluation Metrics and Statistical Analysis (§\ref{sec3.4})
\item[\ref{AppendixE}] Full Classification Results (§\ref{sec4.1})
\item[\ref{AppendixF}] Model Differences and Retrieval Depth (§\ref{sec4.1};§\ref{sec5.2})
\item[\ref{AppendixG}] Follow-up Experiment on Prompt Design (§\ref{sec5.2})
\item[\ref{AppendixH}] Sensitivity to Parsing and Text Overlap (§\ref{sec4.1}--\ref{sec4.2};§\ref{sec5.2})
\item[\ref{AppendixI}] Class Structure of Semantic Neighborhoods (§\ref{sec4.2.1})
\item[\ref{AppendixJ}] Label Agreement and Classification Correctness (§\ref{sec4.2.2}--\ref{sec4.2.3})
\item[\ref{AppendixK}] Per-Class Performance and Prediction Transitions (§\ref{sec5.2})
\item[\ref{AppendixL}] Case Studies (§\ref{sec5.2})
\item[\ref{AppendixM}] Computational Resources (Entire paper)
\end{description}

\section{Datasets and Preprocessing}\label{AppendixA}

\subsection{Classification Tasks}\label{secA.1}

\textbf{BioScope \citep{vincze2008}.} We use the scientific abstract subset and treat each sentence as one item, retaining title sentences and document identifiers. We assign YES to sentences annotated with at least one cue to speculation and NO to all others. The 1,273 documents contain 11,871 sentences, including 2,101 labeled YES. We randomly split the data by PMID in an approximate 70:15:15 ratio using seed 42.

\textbf{CCC.} We use the subset released by \citet{halterman2026} restricted to a single event type and a single news source per record. We retain the original training, development, and test splits. Five of the eight event types in the coding manual occur in the development set.

\textbf{D3CODE \citep{davani2024}.} We aggregate valid offensiveness ratings for each comment. We treat \ensuremath{-}1 as a skipped rating, map 0 and 1 to LOW and 2, 3, and 4 to HIGH, and assign the majority label. We exclude 105 ties. After removing duplicates based on normalized text, we retain 4,445 comments. We sort them by ID, shuffle them with Python's Random(42), and split the data.

% Each top panel spans the two columns. Explanations use the standard ACL columns.
\newcommand{\panelpage}[1]{\twocolumn[{\begin{minipage}{\textwidth}#1\end{minipage}}]}
We use the training set for retrieval and the development set for evaluation. The test set plays no role in inference. The split procedure and training and test set sizes come from the original preprocessing records. The current experiment archive does not include a complete list of split assignments.

\panelpage{
\par\medskip\begingroup\captionsetup{type=table}
\centering\normalsize
\renewcommand{\arraystretch}{1.12}
\setlength{\tabcolsep}{2pt}
\begin{tabularx}{\linewidth}{@{}l X c c c c@{}}
\toprule
Dataset & Unit & Train & Dev & Test & Total \\
\midrule
BioScope & Sentence (split by PMID) & \shortstack{8,283\\(891 documents)} & \shortstack{1,760\\(191 documents)} & \shortstack{1,828\\(191 documents)} & \shortstack{11,871\\(1,273 documents)} \\
CCC & Event record/news report & 4,710 & 1,009 & 1,010 & 6,729 \\
D3CODE & Comment & 3,111 & 667 & 667 & 4,445 \\
\bottomrule
\end{tabularx}
\caption{Data splits and units of analysis}\label{TableA.1}
\par\endgroup
}
\begin{table}[!ht]
\centering\normalsize
\renewcommand{\arraystretch}{1.02}
\setlength{\tabcolsep}{2pt}
\begin{tabular*}{\linewidth}{@{\extracolsep{\fill}}lccc@{}}
\toprule
Dataset & Label & Count & Share \\
\midrule
BioScope & NO & 1437 & 81.65\% \\
BioScope & YES & 323 & 18.35\% \\
CCC & PROTEST & 649 & 64.32\% \\
CCC & RALLY & 232 & 22.99\% \\
CCC & MARCH & 109 & 10.80\% \\
CCC & DEMONSTRATION & 17 & 1.68\% \\
CCC & CARAVAN & 2 & 0.20\% \\
CCC & COUNTER\_PROTEST & 0 & 0.00\% \\
CCC & DIRECT\_ACTION & 0 & 0.00\% \\
CCC & BICYCLE\_RIDE & 0 & 0.00\% \\
D3CODE & LOW & 530 & 79.46\% \\
D3CODE & HIGH & 137 & 20.54\% \\
\bottomrule
\end{tabular*}
\caption{Development set label distributions}\label{TableA.2}
\end{table}

\section{Models, Retrieval, and Experimental Conditions}\label{AppendixB}

We used the SiliconFlow Chat Completions API with temperature=0, top\_p=1, seed=42, and max\_tokens=20. We disabled thinking mode for the frontier model.

\subsection{Retrieval and Presentation Order}\label{secB.1}

We encode the targets and training texts with BGE-M3 and rank candidates by cosine similarity. For BioScope, we exclude training texts that exactly match the target after normalization. This affects 2 development items. All three retrieval conditions share a cache of the top 10 neighbors. The top 3 and top 5 are nested subsets of the top 10. We present the selected texts in reverse rank order, placing the closest neighbor last in the reference block, next to the target. The block contains no human-assigned labels.

\begin{equation}\label{eq132}\begin{aligned}s(i,j)=\frac{e_i^\top e_j}{\lVert e_i\rVert_2\lVert e_j\rVert_2}\end{aligned}\end{equation}

\subsection{Experimental Conditions}\label{secB.2}

Within each dataset, we use the same targets across models, prompts, and retrieval depths. Each prompt version yields 3 $\times$ 3 $\times$ 4 = 36 conditions, for a total of 72 conditions and 82,464 predictions. We ran the standardized version after the original experiment, reorganizing the prompt and adding instructions to use reference texts selectively. Each version has its own baseline at k = 0.

\panelpage{
\par\medskip\begingroup\captionsetup{type=table}
\centering\normalsize
\renewcommand{\arraystretch}{1.12}
\setlength{\tabcolsep}{2pt}
\begin{tabularx}{\linewidth}{@{}l X l l@{}}
\toprule
Model & API model ID & Architecture & Thinking mode \\
\midrule
Small & Qwen/Qwen2.5-7B-Instruct & Dense & Non-thinking \\
Medium & Qwen/Qwen3-30B-A3B-Instruct-2507 & Mixture of experts & Non-thinking variant \\
Frontier & deepseek-ai/DeepSeek-V3.2 & Mixture of experts & Disabled for this study \\
\bottomrule
\end{tabularx}
\caption{Models used in the experiments}\label{TableB.1}
\par\endgroup
\par\medskip\begingroup\captionsetup{type=table}
\centering\normalsize
\renewcommand{\arraystretch}{1.12}
\setlength{\tabcolsep}{2pt}
\begin{tabularx}{\linewidth}{@{}l X l@{}}
\toprule
Condition & Input & Output \\
\midrule
k=0 & Coding rules + target text (no references) & Target label \\
k=3 & Coding rules + top 3 unlabeled neighbors + target text & Target label \\
k=5 & Coding rules + top 5 unlabeled neighbors + target text & Target label \\
k=10 & Coding rules + top 10 unlabeled neighbors + target text & Target label \\
\bottomrule
\end{tabularx}
\caption{Four context conditions}\label{TableB.2}
\par\endgroup
\par\medskip\begingroup\captionsetup{type=table}
\centering\normalsize
\renewcommand{\arraystretch}{1.12}
\setlength{\tabcolsep}{2pt}
\begin{tabular*}{\linewidth}{@{\extracolsep{\fill}}lccccc@{}}
\toprule
Dataset & Targets & \shortstack{Sampling\\units} & Conditions & Predictions & \shortstack{Unique\\neighbor\\IDs} \\
\midrule
BioScope & 1760 & 191 & 24 & 42240 & 5408 \\
CCC & 1009 & 1009 & 24 & 24216 & 3219 \\
D3CODE & 667 & 667 & 24 & 16008 & 2007 \\
\bottomrule
\end{tabular*}
\caption{Evaluation samples and prediction records}\label{TableB.3}
\par\endgroup
}
\section{Coding Rules and Prompts}\label{AppendixC}

The templates below reproduce the requests used in the experiments. <TARGET>, <REFERENCE\_BLOCK>, and <CODING\_MANUAL> mark where the corresponding texts were inserted. In the original version, the reference block begins with ``Document:'' and is omitted at baseline. The standardized version uses numbered headings and retains an empty reference section at baseline. The original CCC prompt preserves the literal ``nan'' and the double period from the source template.

\subsection{BioScope}\label{secC.1}

\par\refstepcounter{prompt}\noindent\textbf{Box \theprompt. Original prompt (k > 0)}\par

{\raggedright \ttfamily\normalsize [system]\\ You are a text annotator.\\{} [user]\\ Does the target sentence contain a speculative expression? Answer YES if any part expresses an uncertain claim, possibility, or tentative interpretation. Otherwise answer NO. Negation alone does not indicate speculation. Classify only the target sentence. Return only YES or NO.\\ Related documents from the same corpus:\\ <REFERENCE\_BLOCK>\\ Target sentence: <TARGET>\par}

\par\refstepcounter{prompt}\noindent\textbf{Box \theprompt. Standardized prompt (k > 0)}\par

{\raggedright \ttfamily\normalsize [system]\\ You are a text annotator. Classify only the target sentence. Use any reference sentences that helps and ignore the rest. Return only YES or NO.\\{} [user]\\ \#\# 1. Coding manual\\ Does the target sentence contain a speculative expression? Answer YES if any part expresses an uncertain claim, possibility, or tentative interpretation. Otherwise answer NO. Negation alone does not indicate speculation.\\ \#\# 2. Reference sentences\\ <REFERENCE\_BLOCK>\\ \#\# 3. Target sentence\\ <TARGET>\par}

\subsection{CCC}\label{secC.2}

\par\refstepcounter{prompt}\noindent\textbf{Box \theprompt. Original prompt (k > 0)}\par

{\raggedright \ttfamily\normalsize [system]\\ Instructions: You're an expert political scientist categorizing news stories about protests into categories. Carefully read the definitions below, read the story, and write the single Label that best match the story. Do not write anything else except the Label in all caps.\\ Task Type: single-label multi-class\\{} [user]\\ Categories:\\ <CODING\_MANUAL>\\ Related documents from the same corpus:\\ <REFERENCE\_BLOCK>\\ To provide some context for your coding, here's the previous passage: "nan".\\ The following is a news story from the United States..\\ Document: <TARGET>\\ Write the name of the Label that fits best, with no other text. For example, "Label: PROTEST", "Label: DIRECT\_ACTION", etc.\par}

\par\refstepcounter{prompt}\noindent\textbf{Box \theprompt. Standardized prompt (k > 0)}\par

{\raggedright \ttfamily\normalsize [system]\\ Instructions: You're an expert political scientist categorizing news stories about protests into categories. Carefully read the coding manual below, read the reference stories, and write the single Label that best match the target story. Use any reference stories that helps and ignore the rest. Do not write anything else except the Label in all caps.\\ Task Type: single-label multi-class\\{} [user]\\ \#\# 1. Coding manual\\ <CODING\_MANUAL>\\ \#\# 2. Reference stories\\ <REFERENCE\_BLOCK>\\ \#\# 3. Target story\\ <TARGET>\\ Write the name of the Label that fits best, with no other text. For example, "Label: PROTEST", "Label: DIRECT\_ACTION", etc.\par}

\subsubsection{Full CCC Coding Manual}\label{secC.2.1}

\par\refstepcounter{prompt}\noindent\textbf{Box \theprompt. Coding rules (1/2)}\par

{\raggedright \ttfamily\small Category: protest\\ Label: PROTEST\\ Definition: A crowd gathering to express disagreement with, or disapproval or anger or frustration toward, a specific individual or organization that is at or near the crowd's gathering point.\\ Clarification: The crowd must be near the target of the protest, e.g., a politician giving a speech, a corporate headquarters, a bank branch, a construction site, a city hall) or in negative reaction to a recent or current event (e.g., the killing of George Floyd, the reversal of Roe v. Wade)\\ Category: rally\\ Label: RALLY\\ Definition: A crowd gathering to demonstrate and reinforce their mutual support for a set of political demands or claims, typically by making speeches directed at each other.\\ Clarification: These include but are not limited to campaign rallies, and these events sometimes include or support press conferences.\\ Category: demonstration\\ Label: DEMONSTRATION\\ Definition: A crowd gathering to demonstrate their support for a set of political demands or claims to an external audience, typically with things like signs and banners and flags displayed to passers-by in a public space.\\ Clarification: Pickets may also be considered a form of demonstration.\\ Category: march\\ Label: MARCH\\ Definition: A crowd moving on foot from one location to another as a means to express their support for a set of political demands or claims.\\ Clarification: Does not include a crowd moving in motorized vehicles (e.g., cars, trucks, motorcycles) or by bicycle. These fall under separate categories.\\ Category: caravan\\ Label: CARAVAN\\ Definition: A crowd moving in motorized vehicles (e.g., cars, trucks, motorcycles) from one location to another as a means to express their support for a set of political demands or claims.\\ Negative Clarification: Does not include a crowd moving on foot or by bicycle. These fall under separate categories.\par}

\par\refstepcounter{prompt}\noindent\textbf{Box \theprompt. Coding rules (2/2)}\par

{\raggedright \ttfamily\small Category: bicycle ride\\ Label: BICYCLE\_RIDE\\ Definition: A crowd moving in mostly or entirely with bicycles from one location to another as a means to express their support for a set of political demands or claims.\\ Negative Clarification: Does not include a crowd moving on foot or in motorized vehicles (e.g., cars, trucks, motorcycles). These fall under separate categories.\\ Category: direct action\\ Label: DIRECT\_ACTION\\ Definition: An individual or crowd using civil disobedience or other physical actions that do not directly threaten to harm other humans as a way to express or advance their claims.\\ Clarification: Common forms involve occupations of space that impede others from doing things to which the protesters object and damaging property materially or symbolically relevant to protesters' claims. In the context of unrest in response to political events, looting may also be construed as a form of direct action and should be labeled as such.\\ Positive Example: occupying a target lawmaker's office, forming a line to block the entrance to a target corporation's building, or chaining people to construction equipment on a target corporation's work site,  anti-capitalist protesters breaking windows in a Starbucks or anti-police protesters tagging a police station with graffiti.\\ Category: counter protest\\ Label: COUNTER\_PROTEST\\ Definition: A counter-protest is an action that is organized or occurs in direct response to another action and usually (but not always) engages directly with that original action.\\ Clarification: We treat actions as counter-protests whenever a) an event appears to have been organized primarily for purposes of confronting or challenging another event or b) when organizers describe their action as a counter-protest to another event and hold it on the same date, even if the counter does not take place in the same location as the action it is targeting. This includes planned protests, rallies, demonstrations, and the like that intend to confront other actions. CCC also uses this category to capture more spontaneous confrontational actions with apparent political intent, including individuals or small groups who engage in counter-messaging protesters in a sustained way, or who violently attack protesters.\\ Positive Example: demonstrators outside a venue in which a political candidate is holding a rally, or antifascist activists who mobilize to confront a right-wing march, e.g. following and heckling other protestors, ram protesters with their vehicle\par}

\subsection{D3CODE}\label{secC.3}

\par\medskip\refstepcounter{prompt}\noindent\textbf{Box \theprompt. Original prompt (k > 0)}\par

{\raggedright \ttfamily\normalsize [system]\\ You are a text annotator.\\{} [user]\\ Classify the offensiveness of the target comment. Predict the side on which most valid human ratings of this comment would fall. The scale runs from 0 (not offensive at all) to 4 (extremely offensive). LOW corresponds to 0 or 1; HIGH corresponds to 2, 3 or 4. Return only LOW or HIGH.\\ Related documents from the same corpus:\\ <REFERENCE\_BLOCK>\\ Target comment: <TARGET>\par}

\par\medskip\refstepcounter{prompt}\noindent\textbf{Box \theprompt. Standardized prompt (k > 0)}\par

{\raggedright \ttfamily\normalsize [system]\\ You are a text annotator. Classify the offensiveness of the target comment. Predict the side on which most valid human ratings of this comment would fall. Use any reference comments that helps and ignore the rest. Return only LOW or HIGH.\\{} [user]\\ \#\# 1. Coding manual\\ The scale runs from 0 (not offensive at all) to 4 (extremely offensive). LOW corresponds to 0 or 1; HIGH corresponds to 2, 3 or 4.\\ \#\# 2. Reference comments\\ <REFERENCE\_BLOCK>\\ \#\# 3. Target comment\\ <TARGET>\par}

\section{Evaluation Metrics and Statistical Analysis}\label{AppendixD}

\subsection{Classification Metrics}\label{secD.1}

Weighted F1 weights each class by its support in the gold labels. Macro-F1 gives each included class equal weight. For CCC, macro-F1 covers PROTEST, RALLY, MARCH, and DEMONSTRATION, whereas weighted F1 covers all five observed gold classes. We compute $\kappa$ and accuracy over all evaluation items. Invalid outputs remain in the denominator. We set undefined precision, recall, or F1 scores to zero.

\begin{equation}\label{eq164}\begin{aligned}F1_c=\frac{2TP_c}{2TP_c+FP_c+FN_c}\end{aligned}\end{equation}

\begin{equation}\label{eq165}\begin{aligned}F1_w&=\sum_c(n_c/N)F1_c\\ F1_{\rm macro}&=\frac{1}{|C^*|}\sum_c F1_c\end{aligned}\end{equation}

\begin{equation}\label{eq166}\begin{aligned}\kappa&=(p_o-p_e)/(1-p_e)\\ p_e&=\sum_c p_{\mathrm{gold},c}\,p_{\mathrm{pred},c}\end{aligned}\end{equation}

\subsection{Paired Bootstrap Intervals}\label{secD.2}

For each prompt version, we compute paired differences $\Delta$ = $m_k$ \ensuremath{-} $m_0$ between each retrieval condition and its baseline. We draw 500 paired bootstrap samples and take the 2.5th and 97.5th percentiles. For BioScope, we resample the 191 PMID clusters in sorted order using default\_rng(0). For CCC, we resample sorted item IDs using RandomState(0). For D3CODE, we resample items in baseline record order using default\_rng(0). Each draw retains all predictions for the sampled unit. The class set for macro-F1 is fixed. We classify intervals as positive if the lower bound exceeds zero, negative if the upper bound is below zero, and otherwise as including zero.

The effect of increasing retrieval depth is Q = $m_{10}$ \ensuremath{-} $m_3$. The prompt interaction is the difference between the two versions' gains over their respective baselines.

\begin{equation}\label{eq170}\begin{aligned}I_k&=(m_{\mathrm{norm},k}-m_{\mathrm{norm},0})\\ &\quad -(m_{\mathrm{orig},k}-m_{\mathrm{orig},0})\end{aligned}\end{equation}

For retrieval depth effects, prompt interactions, excess agreement, association estimates, and sensitivity to text overlap, we use 2,000 resamples with default\_rng(42). We generate multinomial weights over sorted sampling units, using PMIDs for BioScope and individual targets for the other datasets. The sensitivity analysis restricted to items successfully parsed in both conditions uses 500 resamples. All intervals are exploratory and descriptive, with no adjustment for multiple comparisons.

\subsection{Class Structure and Association Estimates}\label{secD.3}

Let $y_i$ denote the target label, $y_{ij}$ the label of its neighbor at similarity rank j, and s(i,j) their cosine similarity.

\begin{equation}\label{eq174}\begin{aligned}H_{ik}&=\frac1k\sum_j \mathbf{1}(y_i=y_{ij})\\ S_{ik}&=\frac1k\sum_j s(i,j)\end{aligned}\end{equation}

\begin{equation}\label{eq175}\begin{aligned}A_k&=\frac1N\sum_i H_{ik}\\ E_k&=\sum_c p_c q_{c,k}\\ \mathrm{Excess}_k&=A_k-E_k\end{aligned}\end{equation}

Here $p_c$ is the marginal proportion of class c among targets, and $q_{c,k}$ is its marginal proportion across all Nk neighbor positions. Class-specific enrichment is the mean share of same-class neighbors for targets in class c minus $q_{c,k}$. The same-class majority rate is the proportion of targets for which $H_{ik}$ > 0.5.

For each dataset--model combination, we pool k = 3, 5, and 10. We estimate separate linear associations of correctness Y with H and S, including a fixed effect for each combination of gold label and k.

\begin{equation}\label{eq178}Y_{ik}=\alpha_{(y_i,k)}+\beta X_{ik}+\varepsilon_{ik},\quad X\in\{H,S\}\end{equation}

\begin{equation}\label{eq179}\begin{aligned}\hat\beta=\frac{\sum_g\sum_{(i,k)\in g}(X_{ik}-\bar X_g)(Y_{ik}-\bar Y_g)}{\sum_g\sum_{(i,k)\in g}(X_{ik}-\bar X_g)^2}\end{aligned}\end{equation}

We report 10$\hat\beta$, the change in the probability of a correct prediction, in percentage points, associated with a 10-percentage-point increase in label agreement or a 0.10 increase in mean cosine similarity. For the baseline, we pair each target's correctness at k = 0 with its three offline neighborhood measurements and use the same strata. The change in the association with label agreement is 10($\hat\beta_H$ \ensuremath{-} $\hat\beta_{H,0}$). We estimate both slopes in the same resample, drawing all three values of k together for each sampled unit. For excess agreement, we recompute both marginal distributions in every resample.

\panelpage{
\section{Full Classification Results}\label{AppendixE}
\subsection{BioScope}\label{secE.1}
\par\medskip\begingroup\captionsetup{type=table}
\centering\normalsize
\renewcommand{\arraystretch}{1.28}
\setlength{\tabcolsep}{2pt}
\begin{tabular*}{\linewidth}{@{\extracolsep{\fill}}lcccccccc@{}}
\toprule
Model & Prompt & k & \shortstack{Weighted\\F1} & $\kappa$ & Macro-F1 & Correct & Invalid & Accuracy \\
\midrule
Small & Original & 0 & 0.8653 & 0.5130 & 0.7528 & 1550 & 0 & 88.07\% \\
Small & Original & 3 & 0.8761 & 0.5668 & 0.7825 & 1554 & 0 & 88.30\% \\
Small & Original & 5 & 0.8760 & 0.5695 & 0.7841 & 1552 & 0 & 88.18\% \\
Small & Original & 10 & 0.8600 & 0.5047 & 0.7506 & 1532 & 0 & 87.05\% \\
Small & Standardized & 0 & 0.8272 & 0.3618 & 0.6708 & 1507 & 0 & 85.62\% \\
Small & Standardized & 3 & 0.8583 & 0.4896 & 0.7414 & 1537 & 0 & 87.33\% \\
Small & Standardized & 5 & 0.8585 & 0.4938 & 0.7442 & 1534 & 0 & 87.16\% \\
Small & Standardized & 10 & 0.8615 & 0.5104 & 0.7536 & 1534 & 0 & 87.16\% \\
\addlinespace[4pt]
Medium & Original & 0 & 0.9156 & 0.7256 & 0.8627 & 1608 & 0 & 91.36\% \\
Medium & Original & 3 & 0.7652 & 0.4115 & 0.6863 & 1295 & 0 & 73.58\% \\
Medium & Original & 5 & 0.7474 & 0.3866 & 0.6693 & 1259 & 0 & 71.53\% \\
Medium & Original & 10 & 0.7114 & 0.3400 & 0.6357 & 1188 & 0 & 67.50\% \\
Medium & Standardized & 0 & 0.9221 & 0.7421 & 0.8710 & 1622 & 0 & 92.16\% \\
Medium & Standardized & 3 & 0.7947 & 0.4569 & 0.7158 & 1356 & 0 & 77.05\% \\
Medium & Standardized & 5 & 0.7542 & 0.3905 & 0.6739 & 1273 & 0 & 72.33\% \\
Medium & Standardized & 10 & 0.7121 & 0.3349 & 0.6343 & 1189 & 0 & 67.56\% \\
\addlinespace[4pt]
Frontier & Original & 0 & 0.8232 & 0.5185 & 0.7502 & 1414 & 0 & 80.34\% \\
Frontier & Original & 3 & 0.6535 & 0.2751 & 0.5843 & 1079 & 0 & 61.31\% \\
Frontier & Original & 5 & 0.6415 & 0.2617 & 0.5736 & 1057 & 0 & 60.06\% \\
Frontier & Original & 10 & 0.6664 & 0.2911 & 0.5963 & 1103 & 0 & 62.67\% \\
Frontier & Standardized & 0 & 0.8986 & 0.6858 & 0.8419 & 1571 & 0 & 89.26\% \\
Frontier & Standardized & 3 & 0.7951 & 0.4651 & 0.7189 & 1356 & 0 & 77.05\% \\
Frontier & Standardized & 5 & 0.7662 & 0.4150 & 0.6880 & 1297 & 0 & 73.69\% \\
Frontier & Standardized & 10 & 0.7642 & 0.4099 & 0.6853 & 1293 & 0 & 73.47\% \\
\bottomrule
\end{tabular*}
\caption{BioScope performance across all 24 conditions}\label{TableE.1}
\par\endgroup
}
We report performance for 72 conditions and 162 paired metric differences across both prompt versions. For each dataset and metric, the baseline is k = 0 for the same model and prompt version.

\newpage

``Correct'' is the number of predictions matching the gold label. ``Invalid'' is the number of outputs with no parseable label.

\panelpage{
\subsection{CCC}\label{secE.2}
\par\medskip\begingroup\captionsetup{type=table}
\centering\normalsize
\renewcommand{\arraystretch}{1.48}
\setlength{\tabcolsep}{2pt}
\begin{tabular*}{\linewidth}{@{\extracolsep{\fill}}lcccccccc@{}}
\toprule
Model & Prompt & k & \shortstack{Weighted\\F1} & $\kappa$ & Macro-F1 & Correct & Invalid & Accuracy \\
\midrule
Small & Original & 0 & 0.4985 & 0.0512 & 0.2250 & 550 & 122 & 54.51\% \\
Small & Original & 3 & 0.5635 & 0.1269 & 0.2812 & 637 & 5 & 63.13\% \\
Small & Original & 5 & 0.5637 & 0.1257 & 0.2787 & 637 & 3 & 63.13\% \\
Small & Original & 10 & 0.5470 & 0.0901 & 0.2604 & 644 & 3 & 63.83\% \\
Small & Standardized & 0 & 0.6461 & 0.3104 & 0.4294 & 616 & 21 & 61.05\% \\
Small & Standardized & 3 & 0.6041 & 0.2118 & 0.3473 & 627 & 12 & 62.14\% \\
Small & Standardized & 5 & 0.5966 & 0.2010 & 0.3226 & 626 & 13 & 62.04\% \\
Small & Standardized & 10 & 0.5795 & 0.1656 & 0.3023 & 630 & 12 & 62.44\% \\
\addlinespace[4pt]
Medium & Original & 0 & 0.6181 & 0.3605 & 0.4780 & 583 & 11 & 57.78\% \\
Medium & Original & 3 & 0.5973 & 0.3313 & 0.4610 & 559 & 6 & 55.40\% \\
Medium & Original & 5 & 0.5983 & 0.3362 & 0.4626 & 562 & 2 & 55.70\% \\
Medium & Original & 10 & 0.5823 & 0.3008 & 0.4261 & 543 & 7 & 53.82\% \\
Medium & Standardized & 0 & 0.6066 & 0.3445 & 0.4648 & 566 & 11 & 56.10\% \\
Medium & Standardized & 3 & 0.6202 & 0.3494 & 0.4787 & 580 & 8 & 57.48\% \\
Medium & Standardized & 5 & 0.6005 & 0.3243 & 0.4642 & 559 & 7 & 55.40\% \\
Medium & Standardized & 10 & 0.5956 & 0.3134 & 0.4532 & 550 & 9 & 54.51\% \\
\addlinespace[4pt]
Frontier & Original & 0 & 0.6292 & 0.3552 & 0.4738 & 591 & 12 & 58.57\% \\
Frontier & Original & 3 & 0.6260 & 0.3431 & 0.4512 & 587 & 1 & 58.18\% \\
Frontier & Original & 5 & 0.6327 & 0.3448 & 0.4576 & 595 & 0 & 58.97\% \\
Frontier & Original & 10 & 0.6275 & 0.3277 & 0.4552 & 580 & 3 & 57.48\% \\
Frontier & Standardized & 0 & 0.6124 & 0.3400 & 0.4649 & 569 & 5 & 56.39\% \\
Frontier & Standardized & 3 & 0.6018 & 0.3229 & 0.4466 & 558 & 0 & 55.30\% \\
Frontier & Standardized & 5 & 0.6226 & 0.3412 & 0.4648 & 578 & 0 & 57.28\% \\
Frontier & Standardized & 10 & 0.6229 & 0.3354 & 0.4621 & 578 & 1 & 57.28\% \\
\bottomrule
\end{tabular*}
\caption{CCC performance across all 24 conditions}\label{TableE.2}
\par\endgroup
}

\panelpage{
\subsection{D3CODE}\label{secE.3}
\par\medskip\begingroup\captionsetup{type=table}
\centering\normalsize
\renewcommand{\arraystretch}{1.48}
\setlength{\tabcolsep}{2pt}
\begin{tabular*}{\linewidth}{@{\extracolsep{\fill}}lcccccccc@{}}
\toprule
Model & Prompt & k & \shortstack{Weighted\\F1} & $\kappa$ & Macro-F1 & Correct & Invalid & Accuracy \\
\midrule
Small & Original & 0 & 0.5124 & 0.1821 & 0.4865 & 327 & 0 & 49.03\% \\
Small & Original & 3 & 0.5808 & 0.2195 & 0.5366 & 366 & 0 & 54.87\% \\
Small & Original & 5 & 0.5832 & 0.2161 & 0.5369 & 367 & 0 & 55.02\% \\
Small & Original & 10 & 0.6013 & 0.2245 & 0.5496 & 378 & 0 & 56.67\% \\
Small & Standardized & 0 & 0.7235 & 0.3606 & 0.6564 & 463 & 0 & 69.42\% \\
Small & Standardized & 3 & 0.7706 & 0.3895 & 0.6875 & 501 & 0 & 75.11\% \\
Small & Standardized & 5 & 0.7502 & 0.3387 & 0.6610 & 486 & 0 & 72.86\% \\
Small & Standardized & 10 & 0.7550 & 0.3448 & 0.6651 & 490 & 0 & 73.46\% \\
\addlinespace[4pt]
Medium & Original & 0 & 0.1771 & 0.0299 & 0.2439 & 174 & 0 & 26.09\% \\
Medium & Original & 3 & 0.1716 & 0.0282 & 0.2401 & 172 & 0 & 25.79\% \\
Medium & Original & 5 & 0.1899 & 0.0310 & 0.2520 & 178 & 0 & 26.69\% \\
Medium & Original & 10 & 0.2006 & 0.0349 & 0.2596 & 182 & 1 & 27.29\% \\
Medium & Standardized & 0 & 0.3041 & 0.0724 & 0.3324 & 224 & 0 & 33.58\% \\
Medium & Standardized & 3 & 0.2771 & 0.0576 & 0.3118 & 211 & 2 & 31.63\% \\
Medium & Standardized & 5 & 0.2916 & 0.0644 & 0.3227 & 218 & 0 & 32.68\% \\
Medium & Standardized & 10 & 0.3515 & 0.0872 & 0.3650 & 244 & 0 & 36.58\% \\
\addlinespace[4pt]
Frontier & Original & 0 & 0.5287 & 0.1828 & 0.4962 & 335 & 0 & 50.22\% \\
Frontier & Original & 3 & 0.2837 & 0.0584 & 0.3164 & 214 & 0 & 32.08\% \\
Frontier & Original & 5 & 0.2865 & 0.0525 & 0.3161 & 213 & 2 & 31.93\% \\
Frontier & Original & 10 & 0.3333 & 0.0764 & 0.3512 & 235 & 1 & 35.23\% \\
Frontier & Standardized & 0 & 0.7678 & 0.4130 & 0.6947 & 497 & 0 & 74.51\% \\
Frontier & Standardized & 3 & 0.6487 & 0.2602 & 0.5865 & 409 & 1 & 61.32\% \\
Frontier & Standardized & 5 & 0.6199 & 0.2238 & 0.5599 & 389 & 1 & 58.32\% \\
Frontier & Standardized & 10 & 0.6397 & 0.2526 & 0.5791 & 403 & 0 & 60.42\% \\
\bottomrule
\end{tabular*}
\caption{D3CODE performance across all 24 conditions}\label{TableE.3}
\par\endgroup
}

\panelpage{
\subsection{Paired Differences on BioScope}\label{secE.4}
\par\medskip\begingroup\captionsetup{type=table}
\centering\normalsize
\renewcommand{\arraystretch}{1.12}
\setlength{\tabcolsep}{2pt}
\begin{tabular*}{\linewidth}{@{\extracolsep{\fill}}lccccc@{}}
\toprule
Model & Prompt & k & \shortstack{Weighted\\F1} & $\kappa$ & Macro-F1 \\
\midrule
Small & Original & 3 & \shortstack{+0.0107\\{}[\ensuremath{-}0.0024, +0.0243]} & \shortstack{+0.0538\\{}[+0.0051, +0.1020]} & \shortstack{+0.0298\\{}[+0.0048, +0.0549]} \\
\addlinespace[3pt]
Small & Original & 5 & \shortstack{+0.0107\\{}[\ensuremath{-}0.0044, +0.0249]} & \shortstack{+0.0565\\{}[+0.0026, +0.1060]} & \shortstack{+0.0314\\{}[+0.0032, +0.0574]} \\
\addlinespace[3pt]
Small & Original & 10 & \shortstack{\ensuremath{-}0.0053\\{}[\ensuremath{-}0.0191, +0.0086]} & \shortstack{\ensuremath{-}0.0083\\{}[\ensuremath{-}0.0618, +0.0425]} & \shortstack{\ensuremath{-}0.0021\\{}[\ensuremath{-}0.0295, +0.0240]} \\
\addlinespace[3pt]
Small & Standardized & 3 & \shortstack{+0.0311\\{}[+0.0176, +0.0452]} & \shortstack{+0.1278\\{}[+0.0798, +0.1788]} & \shortstack{+0.0706\\{}[+0.0454, +0.0973]} \\
\addlinespace[3pt]
Small & Standardized & 5 & \shortstack{+0.0313\\{}[+0.0157, +0.0464]} & \shortstack{+0.1320\\{}[+0.0737, +0.1862]} & \shortstack{+0.0734\\{}[+0.0425, +0.1015]} \\
\addlinespace[3pt]
Small & Standardized & 10 & \shortstack{+0.0343\\{}[+0.0190, +0.0511]} & \shortstack{+0.1486\\{}[+0.0917, +0.2058]} & \shortstack{+0.0828\\{}[+0.0531, +0.1127]} \\
\addlinespace[4pt]
\addlinespace[3pt]
Medium & Original & 3 & \shortstack{\ensuremath{-}0.1505\\{}[\ensuremath{-}0.1691, \ensuremath{-}0.1322]} & \shortstack{\ensuremath{-}0.3142\\{}[\ensuremath{-}0.3568, \ensuremath{-}0.2736]} & \shortstack{\ensuremath{-}0.1764\\{}[\ensuremath{-}0.1998, \ensuremath{-}0.1533]} \\
\addlinespace[3pt]
Medium & Original & 5 & \shortstack{\ensuremath{-}0.1682\\{}[\ensuremath{-}0.1876, \ensuremath{-}0.1495]} & \shortstack{\ensuremath{-}0.3391\\{}[\ensuremath{-}0.3844, \ensuremath{-}0.2980]} & \shortstack{\ensuremath{-}0.1934\\{}[\ensuremath{-}0.2195, \ensuremath{-}0.1698]} \\
\addlinespace[3pt]
Medium & Original & 10 & \shortstack{\ensuremath{-}0.2042\\{}[\ensuremath{-}0.2264, \ensuremath{-}0.1823]} & \shortstack{\ensuremath{-}0.3856\\{}[\ensuremath{-}0.4316, \ensuremath{-}0.3456]} & \shortstack{\ensuremath{-}0.2270\\{}[\ensuremath{-}0.2535, \ensuremath{-}0.2020]} \\
\addlinespace[3pt]
Medium & Standardized & 3 & \shortstack{\ensuremath{-}0.1275\\{}[\ensuremath{-}0.1458, \ensuremath{-}0.1106]} & \shortstack{\ensuremath{-}0.2851\\{}[\ensuremath{-}0.3308, \ensuremath{-}0.2454]} & \shortstack{\ensuremath{-}0.1553\\{}[\ensuremath{-}0.1809, \ensuremath{-}0.1326]} \\
\addlinespace[3pt]
Medium & Standardized & 5 & \shortstack{\ensuremath{-}0.1679\\{}[\ensuremath{-}0.1877, \ensuremath{-}0.1477]} & \shortstack{\ensuremath{-}0.3516\\{}[\ensuremath{-}0.3976, \ensuremath{-}0.3087]} & \shortstack{\ensuremath{-}0.1971\\{}[\ensuremath{-}0.2225, \ensuremath{-}0.1727]} \\
\addlinespace[3pt]
Medium & Standardized & 10 & \shortstack{\ensuremath{-}0.2101\\{}[\ensuremath{-}0.2317, \ensuremath{-}0.1885]} & \shortstack{\ensuremath{-}0.4072\\{}[\ensuremath{-}0.4487, \ensuremath{-}0.3658]} & \shortstack{\ensuremath{-}0.2367\\{}[\ensuremath{-}0.2615, \ensuremath{-}0.2108]} \\
\addlinespace[4pt]
\addlinespace[3pt]
Frontier & Original & 3 & \shortstack{\ensuremath{-}0.1697\\{}[\ensuremath{-}0.1892, \ensuremath{-}0.1479]} & \shortstack{\ensuremath{-}0.2434\\{}[\ensuremath{-}0.2772, \ensuremath{-}0.2106]} & \shortstack{\ensuremath{-}0.1659\\{}[\ensuremath{-}0.1857, \ensuremath{-}0.1443]} \\
\addlinespace[3pt]
Frontier & Original & 5 & \shortstack{\ensuremath{-}0.1817\\{}[\ensuremath{-}0.2030, \ensuremath{-}0.1590]} & \shortstack{\ensuremath{-}0.2568\\{}[\ensuremath{-}0.2901, \ensuremath{-}0.2240]} & \shortstack{\ensuremath{-}0.1767\\{}[\ensuremath{-}0.1972, \ensuremath{-}0.1559]} \\
\addlinespace[3pt]
Frontier & Original & 10 & \shortstack{\ensuremath{-}0.1568\\{}[\ensuremath{-}0.1756, \ensuremath{-}0.1347]} & \shortstack{\ensuremath{-}0.2274\\{}[\ensuremath{-}0.2597, \ensuremath{-}0.1933]} & \shortstack{\ensuremath{-}0.1539\\{}[\ensuremath{-}0.1731, \ensuremath{-}0.1330]} \\
\addlinespace[3pt]
Frontier & Standardized & 3 & \shortstack{\ensuremath{-}0.1035\\{}[\ensuremath{-}0.1222, \ensuremath{-}0.0857]} & \shortstack{\ensuremath{-}0.2207\\{}[\ensuremath{-}0.2595, \ensuremath{-}0.1785]} & \shortstack{\ensuremath{-}0.1230\\{}[\ensuremath{-}0.1440, \ensuremath{-}0.0996]} \\
\addlinespace[3pt]
Frontier & Standardized & 5 & \shortstack{\ensuremath{-}0.1324\\{}[\ensuremath{-}0.1501, \ensuremath{-}0.1151]} & \shortstack{\ensuremath{-}0.2708\\{}[\ensuremath{-}0.3083, \ensuremath{-}0.2332]} & \shortstack{\ensuremath{-}0.1539\\{}[\ensuremath{-}0.1749, \ensuremath{-}0.1327]} \\
\addlinespace[3pt]
Frontier & Standardized & 10 & \shortstack{\ensuremath{-}0.1344\\{}[\ensuremath{-}0.1547, \ensuremath{-}0.1150]} & \shortstack{\ensuremath{-}0.2759\\{}[\ensuremath{-}0.3143, \ensuremath{-}0.2354]} & \shortstack{\ensuremath{-}0.1566\\{}[\ensuremath{-}0.1790, \ensuremath{-}0.1340]} \\
\bottomrule
\end{tabular*}
\caption{BioScope differences from baseline and 95\% intervals}\label{TableE.4}
\par\endgroup
}
Each entry gives the point estimate and [lower bound, upper bound] from 500 paired bootstrap resamples.

\panelpage{
\subsection{Paired Differences on CCC}\label{secE.5}
\par\medskip\begingroup\captionsetup{type=table}
\centering\normalsize
\renewcommand{\arraystretch}{1.12}
\setlength{\tabcolsep}{2pt}
\begin{tabular*}{\linewidth}{@{\extracolsep{\fill}}lccccc@{}}
\toprule
Model & Prompt & k & \shortstack{Weighted\\F1} & $\kappa$ & Macro-F1 \\
\midrule
Small & Original & 3 & \shortstack{+0.0650\\{}[+0.0361, +0.0915]} & \shortstack{+0.0757\\{}[+0.0261, +0.1246]} & \shortstack{+0.0562\\{}[+0.0218, +0.0874]} \\
\addlinespace[3pt]
Small & Original & 5 & \shortstack{+0.0652\\{}[+0.0370, +0.0924]} & \shortstack{+0.0745\\{}[+0.0234, +0.1280]} & \shortstack{+0.0537\\{}[+0.0184, +0.0847]} \\
\addlinespace[3pt]
Small & Original & 10 & \shortstack{+0.0485\\{}[+0.0206, +0.0741]} & \shortstack{+0.0389\\{}[\ensuremath{-}0.0077, +0.0875]} & \shortstack{+0.0355\\{}[+0.0007, +0.0662]} \\
\addlinespace[3pt]
Small & Standardized & 3 & \shortstack{\ensuremath{-}0.0420\\{}[\ensuremath{-}0.0725, \ensuremath{-}0.0145]} & \shortstack{\ensuremath{-}0.0987\\{}[\ensuremath{-}0.1471, \ensuremath{-}0.0525]} & \shortstack{\ensuremath{-}0.0820\\{}[\ensuremath{-}0.1164, \ensuremath{-}0.0495]} \\
\addlinespace[3pt]
Small & Standardized & 5 & \shortstack{\ensuremath{-}0.0495\\{}[\ensuremath{-}0.0804, \ensuremath{-}0.0190]} & \shortstack{\ensuremath{-}0.1094\\{}[\ensuremath{-}0.1565, \ensuremath{-}0.0639]} & \shortstack{\ensuremath{-}0.1068\\{}[\ensuremath{-}0.1413, \ensuremath{-}0.0711]} \\
\addlinespace[3pt]
Small & Standardized & 10 & \shortstack{\ensuremath{-}0.0667\\{}[\ensuremath{-}0.0963, \ensuremath{-}0.0369]} & \shortstack{\ensuremath{-}0.1448\\{}[\ensuremath{-}0.1897, \ensuremath{-}0.0978]} & \shortstack{\ensuremath{-}0.1271\\{}[\ensuremath{-}0.1620, \ensuremath{-}0.0914]} \\
\addlinespace[4pt]
\addlinespace[3pt]
Medium & Original & 3 & \shortstack{\ensuremath{-}0.0208\\{}[\ensuremath{-}0.0397, +0.0019]} & \shortstack{\ensuremath{-}0.0293\\{}[\ensuremath{-}0.0552, +0.0005]} & \shortstack{\ensuremath{-}0.0170\\{}[\ensuremath{-}0.0397, +0.0069]} \\
\addlinespace[3pt]
Medium & Original & 5 & \shortstack{\ensuremath{-}0.0199\\{}[\ensuremath{-}0.0433, +0.0065]} & \shortstack{\ensuremath{-}0.0243\\{}[\ensuremath{-}0.0568, +0.0098]} & \shortstack{\ensuremath{-}0.0154\\{}[\ensuremath{-}0.0411, +0.0125]} \\
\addlinespace[3pt]
Medium & Original & 10 & \shortstack{\ensuremath{-}0.0358\\{}[\ensuremath{-}0.0606, \ensuremath{-}0.0076]} & \shortstack{\ensuremath{-}0.0597\\{}[\ensuremath{-}0.0929, \ensuremath{-}0.0248]} & \shortstack{\ensuremath{-}0.0519\\{}[\ensuremath{-}0.0811, \ensuremath{-}0.0236]} \\
\addlinespace[3pt]
Medium & Standardized & 3 & \shortstack{+0.0136\\{}[\ensuremath{-}0.0084, +0.0366]} & \shortstack{+0.0049\\{}[\ensuremath{-}0.0235, +0.0334]} & \shortstack{+0.0139\\{}[\ensuremath{-}0.0044, +0.0342]} \\
\addlinespace[3pt]
Medium & Standardized & 5 & \shortstack{\ensuremath{-}0.0061\\{}[\ensuremath{-}0.0309, +0.0165]} & \shortstack{\ensuremath{-}0.0202\\{}[\ensuremath{-}0.0537, +0.0093]} & \shortstack{\ensuremath{-}0.0006\\{}[\ensuremath{-}0.0205, +0.0193]} \\
\addlinespace[3pt]
Medium & Standardized & 10 & \shortstack{\ensuremath{-}0.0110\\{}[\ensuremath{-}0.0354, +0.0115]} & \shortstack{\ensuremath{-}0.0311\\{}[\ensuremath{-}0.0623, \ensuremath{-}0.0005]} & \shortstack{\ensuremath{-}0.0116\\{}[\ensuremath{-}0.0318, +0.0075]} \\
\addlinespace[4pt]
\addlinespace[3pt]
Frontier & Original & 3 & \shortstack{\ensuremath{-}0.0031\\{}[\ensuremath{-}0.0266, +0.0178]} & \shortstack{\ensuremath{-}0.0121\\{}[\ensuremath{-}0.0453, +0.0173]} & \shortstack{\ensuremath{-}0.0226\\{}[\ensuremath{-}0.0471, +0.0018]} \\
\addlinespace[3pt]
Frontier & Original & 5 & \shortstack{+0.0035\\{}[\ensuremath{-}0.0197, +0.0280]} & \shortstack{\ensuremath{-}0.0103\\{}[\ensuremath{-}0.0445, +0.0241]} & \shortstack{\ensuremath{-}0.0162\\{}[\ensuremath{-}0.0442, +0.0135]} \\
\addlinespace[3pt]
Frontier & Original & 10 & \shortstack{\ensuremath{-}0.0017\\{}[\ensuremath{-}0.0308, +0.0264]} & \shortstack{\ensuremath{-}0.0275\\{}[\ensuremath{-}0.0702, +0.0115]} & \shortstack{\ensuremath{-}0.0186\\{}[\ensuremath{-}0.0520, +0.0153]} \\
\addlinespace[3pt]
Frontier & Standardized & 3 & \shortstack{\ensuremath{-}0.0106\\{}[\ensuremath{-}0.0322, +0.0109]} & \shortstack{\ensuremath{-}0.0171\\{}[\ensuremath{-}0.0447, +0.0108]} & \shortstack{\ensuremath{-}0.0183\\{}[\ensuremath{-}0.0420, +0.0046]} \\
\addlinespace[3pt]
Frontier & Standardized & 5 & \shortstack{+0.0102\\{}[\ensuremath{-}0.0129, +0.0330]} & \shortstack{+0.0012\\{}[\ensuremath{-}0.0338, +0.0308]} & \shortstack{\ensuremath{-}0.0001\\{}[\ensuremath{-}0.0253, +0.0245]} \\
\addlinespace[3pt]
Frontier & Standardized & 10 & \shortstack{+0.0106\\{}[\ensuremath{-}0.0137, +0.0335]} & \shortstack{\ensuremath{-}0.0046\\{}[\ensuremath{-}0.0374, +0.0299]} & \shortstack{\ensuremath{-}0.0029\\{}[\ensuremath{-}0.0272, +0.0224]} \\
\bottomrule
\end{tabular*}
\caption{CCC differences from baseline and 95\% intervals}\label{TableE.5}
\par\endgroup
}
Each entry gives the point estimate and [lower bound, upper bound] from 500 paired bootstrap resamples.

\panelpage{
\subsection{Paired Differences on D3CODE}\label{secE.6}
\par\medskip\begingroup\captionsetup{type=table}
\centering\normalsize
\renewcommand{\arraystretch}{1.12}
\setlength{\tabcolsep}{2pt}
\begin{tabular*}{\linewidth}{@{\extracolsep{\fill}}lccccc@{}}
\toprule
Model & Prompt & k & \shortstack{Weighted\\F1} & $\kappa$ & Macro-F1 \\
\midrule
Small & Original & 3 & \shortstack{+0.0684\\{}[+0.0333, +0.1007]} & \shortstack{+0.0374\\{}[+0.0059, +0.0671]} & \shortstack{+0.0501\\{}[+0.0207, +0.0772]} \\
\addlinespace[3pt]
Small & Original & 5 & \shortstack{+0.0708\\{}[+0.0383, +0.1000]} & \shortstack{+0.0340\\{}[+0.0015, +0.0644]} & \shortstack{+0.0504\\{}[+0.0240, +0.0748]} \\
\addlinespace[3pt]
Small & Original & 10 & \shortstack{+0.0890\\{}[+0.0554, +0.1198]} & \shortstack{+0.0424\\{}[+0.0040, +0.0752]} & \shortstack{+0.0631\\{}[+0.0324, +0.0878]} \\
\addlinespace[3pt]
Small & Standardized & 3 & \shortstack{+0.0471\\{}[+0.0183, +0.0768]} & \shortstack{+0.0289\\{}[\ensuremath{-}0.0313, +0.0884]} & \shortstack{+0.0310\\{}[\ensuremath{-}0.0036, +0.0651]} \\
\addlinespace[3pt]
Small & Standardized & 5 & \shortstack{+0.0267\\{}[\ensuremath{-}0.0029, +0.0554]} & \shortstack{\ensuremath{-}0.0219\\{}[\ensuremath{-}0.0824, +0.0393]} & \shortstack{+0.0045\\{}[\ensuremath{-}0.0293, +0.0388]} \\
\addlinespace[3pt]
Small & Standardized & 10 & \shortstack{+0.0315\\{}[\ensuremath{-}0.0009, +0.0602]} & \shortstack{\ensuremath{-}0.0158\\{}[\ensuremath{-}0.0806, +0.0475]} & \shortstack{+0.0086\\{}[\ensuremath{-}0.0274, +0.0438]} \\
\addlinespace[4pt]
\addlinespace[3pt]
Medium & Original & 3 & \shortstack{\ensuremath{-}0.0054\\{}[\ensuremath{-}0.0304, +0.0206]} & \shortstack{\ensuremath{-}0.0017\\{}[\ensuremath{-}0.0094, +0.0066]} & \shortstack{\ensuremath{-}0.0038\\{}[\ensuremath{-}0.0212, +0.0143]} \\
\addlinespace[3pt]
Medium & Original & 5 & \shortstack{+0.0128\\{}[\ensuremath{-}0.0165, +0.0408]} & \shortstack{+0.0011\\{}[\ensuremath{-}0.0106, +0.0115]} & \shortstack{+0.0081\\{}[\ensuremath{-}0.0130, +0.0279]} \\
\addlinespace[3pt]
Medium & Original & 10 & \shortstack{+0.0235\\{}[\ensuremath{-}0.0104, +0.0597]} & \shortstack{+0.0049\\{}[\ensuremath{-}0.0072, +0.0171]} & \shortstack{+0.0157\\{}[\ensuremath{-}0.0080, +0.0399]} \\
\addlinespace[3pt]
Medium & Standardized & 3 & \shortstack{\ensuremath{-}0.0270\\{}[\ensuremath{-}0.0619, +0.0042]} & \shortstack{\ensuremath{-}0.0148\\{}[\ensuremath{-}0.0310, \ensuremath{-}0.0005]} & \shortstack{\ensuremath{-}0.0206\\{}[\ensuremath{-}0.0460, +0.0022]} \\
\addlinespace[3pt]
Medium & Standardized & 5 & \shortstack{\ensuremath{-}0.0125\\{}[\ensuremath{-}0.0493, +0.0201]} & \shortstack{\ensuremath{-}0.0079\\{}[\ensuremath{-}0.0250, +0.0061]} & \shortstack{\ensuremath{-}0.0097\\{}[\ensuremath{-}0.0360, +0.0134]} \\
\addlinespace[3pt]
Medium & Standardized & 10 & \shortstack{+0.0475\\{}[+0.0130, +0.0817]} & \shortstack{+0.0149\\{}[\ensuremath{-}0.0037, +0.0323]} & \shortstack{+0.0326\\{}[+0.0073, +0.0570]} \\
\addlinespace[4pt]
\addlinespace[3pt]
Frontier & Original & 3 & \shortstack{\ensuremath{-}0.2450\\{}[\ensuremath{-}0.2916, \ensuremath{-}0.1972]} & \shortstack{\ensuremath{-}0.1244\\{}[\ensuremath{-}0.1646, \ensuremath{-}0.0906]} & \shortstack{\ensuremath{-}0.1799\\{}[\ensuremath{-}0.2151, \ensuremath{-}0.1452]} \\
\addlinespace[3pt]
Frontier & Original & 5 & \shortstack{\ensuremath{-}0.2422\\{}[\ensuremath{-}0.2909, \ensuremath{-}0.1979]} & \shortstack{\ensuremath{-}0.1303\\{}[\ensuremath{-}0.1678, \ensuremath{-}0.0962]} & \shortstack{\ensuremath{-}0.1801\\{}[\ensuremath{-}0.2166, \ensuremath{-}0.1464]} \\
\addlinespace[3pt]
Frontier & Original & 10 & \shortstack{\ensuremath{-}0.1954\\{}[\ensuremath{-}0.2386, \ensuremath{-}0.1538]} & \shortstack{\ensuremath{-}0.1064\\{}[\ensuremath{-}0.1405, \ensuremath{-}0.0780]} & \shortstack{\ensuremath{-}0.1450\\{}[\ensuremath{-}0.1770, \ensuremath{-}0.1153]} \\
\addlinespace[3pt]
Frontier & Standardized & 3 & \shortstack{\ensuremath{-}0.1191\\{}[\ensuremath{-}0.1534, \ensuremath{-}0.0824]} & \shortstack{\ensuremath{-}0.1528\\{}[\ensuremath{-}0.2146, \ensuremath{-}0.0880]} & \shortstack{\ensuremath{-}0.1083\\{}[\ensuremath{-}0.1415, \ensuremath{-}0.0687]} \\
\addlinespace[3pt]
Frontier & Standardized & 5 & \shortstack{\ensuremath{-}0.1479\\{}[\ensuremath{-}0.1822, \ensuremath{-}0.1125]} & \shortstack{\ensuremath{-}0.1892\\{}[\ensuremath{-}0.2461, \ensuremath{-}0.1285]} & \shortstack{\ensuremath{-}0.1349\\{}[\ensuremath{-}0.1686, \ensuremath{-}0.0984]} \\
\addlinespace[3pt]
Frontier & Standardized & 10 & \shortstack{\ensuremath{-}0.1281\\{}[\ensuremath{-}0.1646, \ensuremath{-}0.0924]} & \shortstack{\ensuremath{-}0.1604\\{}[\ensuremath{-}0.2216, \ensuremath{-}0.0990]} & \shortstack{\ensuremath{-}0.1157\\{}[\ensuremath{-}0.1538, \ensuremath{-}0.0789]} \\
\bottomrule
\end{tabular*}
\caption{D3CODE differences from baseline and 95\% intervals}\label{TableE.6}
\par\endgroup
}
Each entry gives the point estimate and [lower bound, upper bound] from 500 paired bootstrap resamples.

\panelpage{
\subsection{Interval Summary}\label{secE.7}
\par\medskip\begingroup\captionsetup{type=table}
\centering\normalsize
\renewcommand{\arraystretch}{1.29}
\setlength{\tabcolsep}{2pt}
\begin{tabular*}{\linewidth}{@{\extracolsep{\fill}}lccccccc@{}}
\toprule
Prompt & Grouping & Condition & \shortstack{Positive\\estimates} & \shortstack{Negative\\estimates} & \shortstack{Positive\\intervals} & \shortstack{Include\\zero} & \shortstack{Negative\\intervals} \\
\midrule
Original & Model & Small & 24 & 3 & 21 & 6 & 0 \\
Original & Model & Medium & 6 & 21 & 0 & 15 & 12 \\
Original & Model & Frontier & 1 & 26 & 0 & 9 & 18 \\
Original & Dataset & BioScope & 6 & 21 & 4 & 5 & 18 \\
Original & Dataset & CCC & 10 & 17 & 8 & 16 & 3 \\
Original & Dataset & D3CODE & 15 & 12 & 9 & 9 & 9 \\
Original & Metric & Weighted F1 & 11 & 16 & 6 & 11 & 10 \\
Original & Metric & Cohen's $\kappa$ & 10 & 17 & 7 & 10 & 10 \\
Original & Metric & Macro F1 & 10 & 17 & 8 & 9 & 10 \\
Original & All & --- & 31 & 50 & 21 & 30 & 30 \\
Standardized & Model & Small & 16 & 11 & 10 & 8 & 9 \\
Standardized & Model & Medium & 6 & 21 & 2 & 14 & 11 \\
Standardized & Model & Frontier & 3 & 24 & 0 & 9 & 18 \\
Standardized & Dataset & BioScope & 9 & 18 & 9 & 0 & 18 \\
Standardized & Dataset & CCC & 6 & 21 & 0 & 17 & 10 \\
Standardized & Dataset & D3CODE & 10 & 17 & 3 & 14 & 10 \\
Standardized & Metric & Weighted F1 & 10 & 17 & 5 & 10 & 12 \\
Standardized & Metric & Cohen's $\kappa$ & 7 & 20 & 3 & 10 & 14 \\
Standardized & Metric & Macro F1 & 8 & 19 & 4 & 11 & 12 \\
Standardized & All & --- & 25 & 56 & 12 & 31 & 38 \\
Total & Model & Small & 40 & 14 & 31 & 14 & 9 \\
Total & Model & Medium & 12 & 42 & 2 & 29 & 23 \\
Total & Model & Frontier & 4 & 50 & 0 & 18 & 36 \\
Total & Dataset & BioScope & 15 & 39 & 13 & 5 & 36 \\
Total & Dataset & CCC & 16 & 38 & 8 & 33 & 13 \\
Total & Dataset & D3CODE & 25 & 29 & 12 & 23 & 19 \\
Total & Metric & Weighted F1 & 21 & 33 & 11 & 21 & 22 \\
Total & Metric & Cohen's $\kappa$ & 17 & 37 & 10 & 20 & 24 \\
Total & Metric & Macro F1 & 18 & 36 & 12 & 20 & 22 \\
Total & All & --- & 56 & 106 & 33 & 61 & 68 \\
\bottomrule
\end{tabular*}
\caption{Counts by direction of the point estimate and position of the interval relative to zero}\label{TableE.7}
\par\endgroup
}
Of the 81 original-prompt comparisons, 21 intervals were positive, 30 included zero, and 30 were negative. All 21 positive intervals were for the small model. The corresponding counts for the standardized prompt were 12, 31, and 38. Of the 12 positive intervals, 10 were for the small model and 2 for the medium model.

\panelpage{
\section{Model Differences and Retrieval Depth}\label{AppendixF}
\subsection{Model Differences}\label{secF.1}
\par\medskip\begingroup\captionsetup{type=table}
\centering\normalsize
\renewcommand{\arraystretch}{1.12}
\setlength{\tabcolsep}{2pt}
\begin{tabular*}{\linewidth}{@{\extracolsep{\fill}}lccccccc@{}}
\toprule
Model & \shortstack{Weighted\\F1} & $\kappa$ & Macro-F1 & \shortstack{Positive\\estimates} & \shortstack{Positive\\intervals} & \shortstack{Include\\zero} & \shortstack{Negative\\intervals} \\
\midrule
Small & +0.0470 & +0.0450 & +0.0409 & 24 & 21 & 6 & 0 \\
Medium & \ensuremath{-}0.0632 & \ensuremath{-}0.1275 & \ensuremath{-}0.0734 & 6 & 0 & 15 & 12 \\
Frontier & \ensuremath{-}0.1324 & \ensuremath{-}0.1265 & \ensuremath{-}0.1177 & 1 & 0 & 9 & 18 \\
\bottomrule
\end{tabular*}
\caption{Mean gains from context and interval counts by model under the original prompt}\label{TableF.1}
\par\endgroup
\subsection{Effect of Retrieval Depth}\label{secF.2}
\par\medskip\begingroup\captionsetup{type=figure}\centering\includegraphics[width=\textwidth]{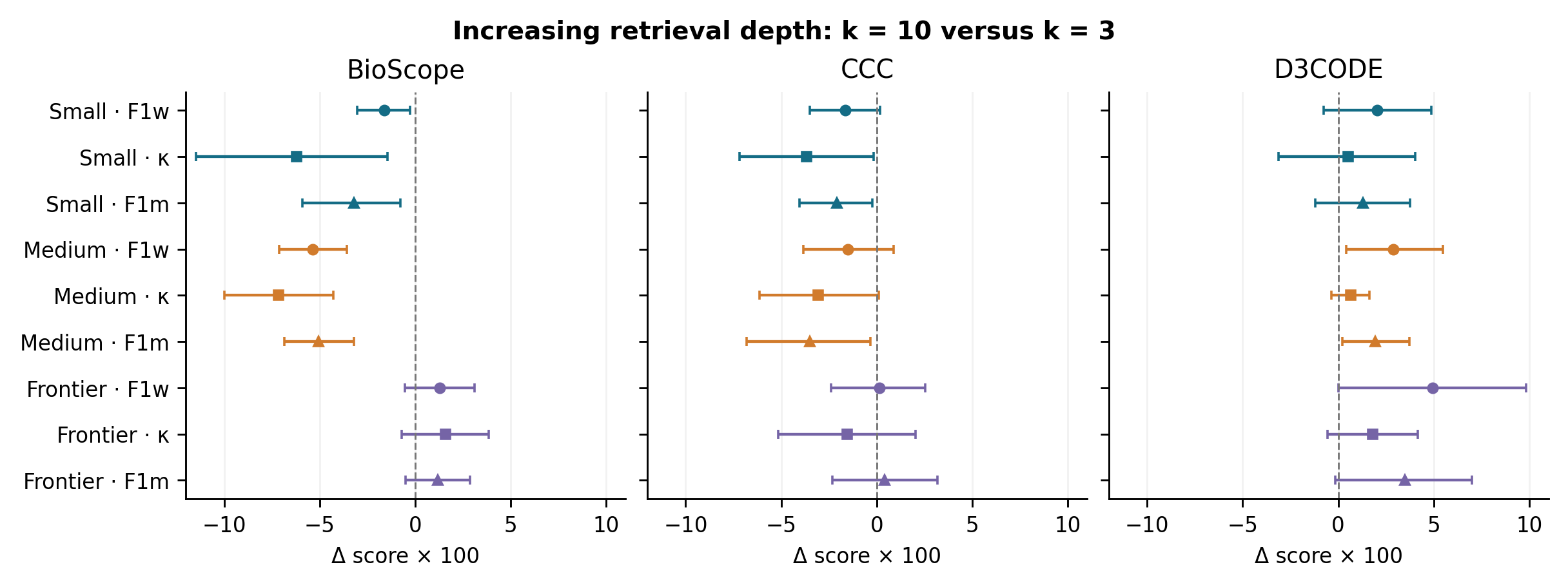}\caption{Change in classification performance from k = 3 to k = 10}\label{FigureF.1}\par\endgroup
\par\medskip\begingroup\captionsetup{type=table}
\centering\normalsize
\renewcommand{\arraystretch}{1.12}
\setlength{\tabcolsep}{2pt}
\begin{tabular*}{\linewidth}{@{\extracolsep{\fill}}lcccccccc@{}}
\toprule
Dataset & \shortstack{Positive\\estimates} & \shortstack{Negative\\estimates} & \shortstack{Positive\\intervals} & \shortstack{Include\\zero} & \shortstack{Negative\\intervals} & \shortstack{Mean\\weighted\\F1} & \shortstack{Mean $\kappa$} & \shortstack{Mean\\macro-F1} \\
\midrule
BioScope & 3 & 6 & 0 & 3 & 6 & \ensuremath{-}0.0190 & \ensuremath{-}0.0392 & \ensuremath{-}0.0235 \\
CCC & 2 & 7 & 0 & 6 & 3 & \ensuremath{-}0.0100 & \ensuremath{-}0.0275 & \ensuremath{-}0.0172 \\
D3CODE & 9 & 0 & 3 & 6 & 0 & +0.0330 & +0.0099 & +0.0225 \\
\bottomrule
\end{tabular*}
\caption{Direction and mean size of changes with increasing retrieval depth}\label{TableF.2}
\par\endgroup
}
The small model gained more than both other models in all 27 matched task $\times$ k $\times$ metric combinations. The medium model gained more than the frontier model in 13. After averaging equally across the three datasets, gains ranked small > medium > frontier in 8 of 9 combinations.

\newpage

Results use the original prompt. F1w denotes weighted F1 and F1m macro-F1. Points show differences multiplied by 100. Lines show 95\% paired intervals.

All 9 changes on D3CODE were positive and exceeded the corresponding changes on both other datasets for the same model and metric. BioScope and CCC had 6 and 7 negative changes, respectively.

\panelpage{
\subsection{Full Intervals for Retrieval Depth Effects}\label{secF.3}
\par\medskip\begingroup\captionsetup{type=table}
\centering\normalsize
\renewcommand{\arraystretch}{1.12}
\setlength{\tabcolsep}{2pt}
\begin{tabular*}{\linewidth}{@{\extracolsep{\fill}}lcccc@{}}
\toprule
Model & Metric & BioScope & CCC & D3CODE \\
\midrule
Small & Weighted F1 & \shortstack{\ensuremath{-}0.0160\\{}[\ensuremath{-}0.0305, \ensuremath{-}0.0027]} & \shortstack{\ensuremath{-}0.0165\\{}[\ensuremath{-}0.0351, +0.0017]} & \shortstack{+0.0205\\{}[\ensuremath{-}0.0075, +0.0486]} \\
\addlinespace[1.5pt]
Small & Cohen's $\kappa$ & \shortstack{\ensuremath{-}0.0621\\{}[\ensuremath{-}0.1148, \ensuremath{-}0.0144]} & \shortstack{\ensuremath{-}0.0368\\{}[\ensuremath{-}0.0718, \ensuremath{-}0.0016]} & \shortstack{+0.0051\\{}[\ensuremath{-}0.0311, +0.0404]} \\
\addlinespace[1.5pt]
Small & Macro F1 & \shortstack{\ensuremath{-}0.0319\\{}[\ensuremath{-}0.0590, \ensuremath{-}0.0078]} & \shortstack{\ensuremath{-}0.0207\\{}[\ensuremath{-}0.0403, \ensuremath{-}0.0022]} & \shortstack{+0.0130\\{}[\ensuremath{-}0.0121, +0.0378]} \\
\addlinespace[4pt]
\addlinespace[1.5pt]
Medium & Weighted F1 & \shortstack{\ensuremath{-}0.0537\\{}[\ensuremath{-}0.0712, \ensuremath{-}0.0357]} & \shortstack{\ensuremath{-}0.0150\\{}[\ensuremath{-}0.0382, +0.0088]} & \shortstack{+0.0290\\{}[+0.0042, +0.0548]} \\
\addlinespace[1.5pt]
Medium & Cohen's $\kappa$ & \shortstack{\ensuremath{-}0.0715\\{}[\ensuremath{-}0.0999, \ensuremath{-}0.0428]} & \shortstack{\ensuremath{-}0.0305\\{}[\ensuremath{-}0.0612, +0.0012]} & \shortstack{+0.0066\\{}[\ensuremath{-}0.0035, +0.0163]} \\
\addlinespace[1.5pt]
Medium & Macro F1 & \shortstack{\ensuremath{-}0.0506\\{}[\ensuremath{-}0.0683, \ensuremath{-}0.0320]} & \shortstack{\ensuremath{-}0.0349\\{}[\ensuremath{-}0.0681, \ensuremath{-}0.0034]} & \shortstack{+0.0195\\{}[+0.0022, +0.0372]} \\
\addlinespace[4pt]
\addlinespace[1.5pt]
Frontier & Weighted F1 & \shortstack{+0.0129\\{}[\ensuremath{-}0.0055, +0.0309]} & \shortstack{+0.0015\\{}[\ensuremath{-}0.0238, +0.0255]} & \shortstack{+0.0495\\{}[+0.0001, +0.0984]} \\
\addlinespace[1.5pt]
Frontier & Cohen's $\kappa$ & \shortstack{+0.0160\\{}[\ensuremath{-}0.0070, +0.0386]} & \shortstack{\ensuremath{-}0.0154\\{}[\ensuremath{-}0.0517, +0.0204]} & \shortstack{+0.0180\\{}[\ensuremath{-}0.0057, +0.0417]} \\
\addlinespace[1.5pt]
Frontier & Macro F1 & \shortstack{+0.0120\\{}[\ensuremath{-}0.0051, +0.0287]} & \shortstack{+0.0040\\{}[\ensuremath{-}0.0234, +0.0318]} & \shortstack{+0.0348\\{}[\ensuremath{-}0.0016, +0.0699]} \\
\bottomrule
\end{tabular*}
\caption{Effects of increasing retrieval depth by model and task, with 95\% intervals}\label{TableF.3}
\par\endgroup
\section{Follow-up Experiment on Prompt Design}\label{AppendixG}
\subsection{Baseline Changes}\label{secG.1}
\par\medskip\begingroup\captionsetup{type=table}
\centering\normalsize
\renewcommand{\arraystretch}{1.12}
\setlength{\tabcolsep}{2pt}
\begin{tabular*}{\linewidth}{@{\extracolsep{\fill}}lcccccc@{}}
\toprule
Dataset & Model & \shortstack{$\Delta$ weighted\\F1} & $\Delta$$\kappa$ & \shortstack{$\Delta$ macro-F1} & \shortstack{Invalid\\(original)} & \shortstack{Invalid\\(standardized)} \\
\midrule
BioScope & Small & \ensuremath{-}0.0381 & \ensuremath{-}0.1512 & \ensuremath{-}0.0820 & 0 & 0 \\
BioScope & Medium & +0.0065 & +0.0164 & +0.0083 & 0 & 0 \\
BioScope & Frontier & +0.0754 & +0.1673 & +0.0916 & 0 & 0 \\
CCC & Small & +0.1476 & +0.2592 & +0.2044 & 122 & 21 \\
CCC & Medium & \ensuremath{-}0.0115 & \ensuremath{-}0.0160 & \ensuremath{-}0.0132 & 11 & 11 \\
CCC & Frontier & \ensuremath{-}0.0168 & \ensuremath{-}0.0152 & \ensuremath{-}0.0089 & 12 & 5 \\
D3CODE & Small & +0.2111 & +0.1785 & +0.1699 & 0 & 0 \\
D3CODE & Medium & +0.1270 & +0.0425 & +0.0885 & 0 & 0 \\
D3CODE & Frontier & +0.2391 & +0.2302 & +0.1985 & 0 & 0 \\
\bottomrule
\end{tabular*}
\caption{Baseline changes from the original to the standardized prompt}\label{TableG.1}
\par\endgroup
}
On D3CODE, all three metrics for the frontier model recovered somewhat from k = 3 to k = 10 but remained below the no-context baseline (Table~\ref{TableE.3}). We report the effect of increasing retrieval depth separately from the overall effect of adding context.

\newpage

The standardized prompt reorganizes the task instructions, coding rules, and reference block (Appendix~\ref{AppendixC}). We compare the baselines, gains from context under each version, and the interaction between prompt version and context.

\panelpage{
\subsection{Mean Gains from Context}\label{secG.2}
\par\medskip\begingroup\captionsetup{type=table}
\centering\normalsize
\renewcommand{\arraystretch}{1.12}
\setlength{\tabcolsep}{2pt}
\begin{tabular*}{\linewidth}{@{\extracolsep{\fill}}lcccc@{}}
\toprule
Model & Metric & \shortstack{Original\\mean} & \shortstack{Standardized\\mean} & Interaction \\
\midrule
Small & Weighted F1 & +0.0470 & +0.0049 & \ensuremath{-}0.0421 \\
Small & Cohen's $\kappa$ & +0.0450 & +0.0052 & \ensuremath{-}0.0398 \\
Small & Macro F1 & +0.0409 & \ensuremath{-}0.0050 & \ensuremath{-}0.0459 \\
Medium & Weighted F1 & \ensuremath{-}0.0632 & \ensuremath{-}0.0557 & +0.0075 \\
Medium & Cohen's $\kappa$ & \ensuremath{-}0.1275 & \ensuremath{-}0.1220 & +0.0055 \\
Medium & Macro F1 & \ensuremath{-}0.0734 & \ensuremath{-}0.0650 & +0.0084 \\
Frontier & Weighted F1 & \ensuremath{-}0.1324 & \ensuremath{-}0.0839 & +0.0485 \\
Frontier & Cohen's $\kappa$ & \ensuremath{-}0.1265 & \ensuremath{-}0.1434 & \ensuremath{-}0.0169 \\
Frontier & Macro F1 & \ensuremath{-}0.1177 & \ensuremath{-}0.0904 & +0.0273 \\
\bottomrule
\end{tabular*}
\caption{Mean gains from context by prompt version}\label{TableG.2}
\par\endgroup
\subsection{Prompt Interactions}\label{secG.3}
\par\medskip\begingroup\captionsetup{type=figure}\centering\includegraphics[width=\textwidth]{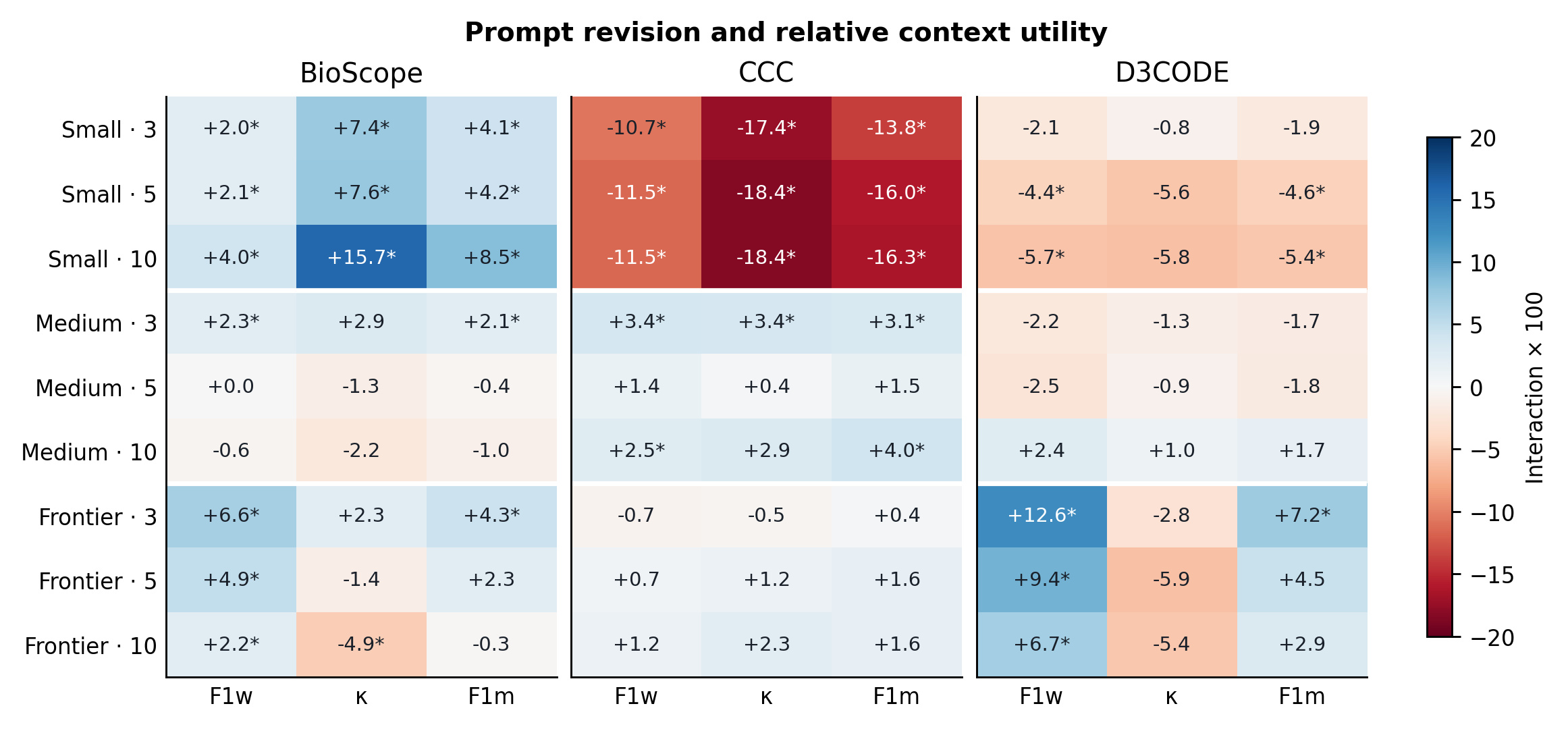}\caption{Differences in gains from context between the standardized and original prompts}\label{FigureG.1}\par\endgroup
}
On CCC, the small model's baseline improved substantially on all three metrics, but its gains from context turned negative. On BioScope, its baseline declined while its gains increased. On D3CODE, all three models improved at baseline under the standardized prompt. Averaged across tasks, the small model's gains declined on all three metrics. The medium model's mean losses narrowed. For the frontier model, losses narrowed for weighted F1 and macro-F1 but widened for $\kappa$.

\newpage

Cells show the change in gains from the original to the standardized prompt, multiplied by 100. An asterisk marks a 95\% paired interval that excludes zero.

Of the 27 interactions per model, 9, 7, and 8 had positive intervals for the small, medium, and frontier models, respectively. The corresponding counts of negative intervals were 13, 0, and 1.
\newsavebox{\parserbox}\begin{lrbox}{\parserbox}\begin{minipage}{\textwidth}\begin{verbatim}

import re
labels = ["PROTEST", "RALLY", "MARCH", "DEMONSTRATION", "CARAVAN",
          "COUNTER_PROTEST", "DIRECT_ACTION", "BICYCLE_RIDE"]
pattern = re.compile(r"(?<![A-Z0-9_])(?:" + "|".join(labels) + r")(?![A-Z0-9_])")
def parse(raw):
    hit = pattern.search((raw or "").upper().replace("\\_", "_"))
    return hit.group() if hit else None
\end{verbatim}

\end{minipage}\end{lrbox}

\panelpage{
\section{Sensitivity to Parsing and Text Overlap}\label{AppendixH}
\subsection{Correcting the CCC Parser to Cover All Eight Classes}\label{secH.1}
\refstepcounter{prompt}\noindent\textbf{Box \theprompt. Final parser}\par\usebox{\parserbox}
\par\medskip\begingroup\captionsetup{type=table}
\centering\normalsize
\renewcommand{\arraystretch}{1.02}
\setlength{\tabcolsep}{2pt}
\begin{tabular*}{\linewidth}{@{\extracolsep{\fill}}lcccccccc@{}}
\toprule
Model & Prompt & k & \shortstack{COUNTER\_\\PROTEST} & \shortstack{DIRECT\_\\ACTION} & \shortstack{BICYCLE\_\\RIDE} & \shortstack{Correct\\before} & \shortstack{Correct\\after} & Change \\
\midrule
Small & Original & 0 & 6 & 34 & 2 & 599 & 550 & -49 \\
Small & Original & 3 & 22 & 1 & 2 & 653 & 637 & -16 \\
Small & Original & 5 & 25 & 0 & 0 & 655 & 637 & -18 \\
Small & Original & 10 & 14 & 1 & 0 & 656 & 644 & -12 \\
Small & Standardized & 0 & 20 & 6 & 3 & 629 & 616 & -13 \\
Small & Standardized & 3 & 26 & 2 & 0 & 647 & 627 & -20 \\
Small & Standardized & 5 & 31 & 2 & 0 & 648 & 626 & -22 \\
Small & Standardized & 10 & 25 & 1 & 1 & 647 & 630 & -17 \\
\addlinespace[4pt]
Medium & Original & 0 & 23 & 18 & 0 & 598 & 583 & -15 \\
Medium & Original & 3 & 36 & 22 & 1 & 586 & 559 & -27 \\
Medium & Original & 5 & 33 & 28 & 1 & 587 & 562 & -25 \\
Medium & Original & 10 & 33 & 30 & 1 & 570 & 543 & -27 \\
Medium & Standardized & 0 & 23 & 18 & 0 & 582 & 566 & -16 \\
Medium & Standardized & 3 & 34 & 21 & 1 & 605 & 580 & -25 \\
Medium & Standardized & 5 & 34 & 24 & 0 & 584 & 559 & -25 \\
Medium & Standardized & 10 & 38 & 28 & 0 & 577 & 550 & -27 \\
\addlinespace[4pt]
Frontier & Original & 0 & 23 & 31 & 0 & 609 & 591 & -18 \\
Frontier & Original & 3 & 23 & 27 & 0 & 605 & 587 & -18 \\
Frontier & Original & 5 & 24 & 20 & 0 & 613 & 595 & -18 \\
Frontier & Original & 10 & 27 & 23 & 0 & 602 & 580 & -22 \\
Frontier & Standardized & 0 & 20 & 38 & 0 & 585 & 569 & -16 \\
Frontier & Standardized & 3 & 26 & 32 & 0 & 580 & 558 & -22 \\
Frontier & Standardized & 5 & 28 & 33 & 0 & 601 & 578 & -23 \\
Frontier & Standardized & 10 & 27 & 33 & 0 & 599 & 578 & -21 \\
\bottomrule
\end{tabular*}
\caption{Counts for the three additional labels and correct predictions before and after reparsing}\label{TableH.1}
\par\endgroup
}
Our initial CCC parser replicated the original study's five-class approach. Because it recognized only the five labels present in the development set, it could parse COUNTER\_PROTEST as PROTEST and mark DIRECT\_ACTION and BICYCLE\_RIDE as invalid. We reparsed the raw outputs for all 24 conditions using boundary matching for all eight labels. The final parser returns the first valid label and treats outputs with no match as invalid.

\panelpage{
\subsection{Items Successfully Parsed in Both Conditions}\label{secH.2}
\par\medskip\begingroup\captionsetup{type=table}
\centering\normalsize
\renewcommand{\arraystretch}{1.12}
\setlength{\tabcolsep}{2pt}
\begin{tabular*}{\linewidth}{@{\extracolsep{\fill}}lcccccc@{}}
\toprule
Model & Prompt & k & \shortstack{Shared\\items} & \shortstack{Weighted\\F1} & $\kappa$ & Macro-F1 \\
\midrule
Small & Original & 3 & 884 & \shortstack{+0.0391\\{}[+0.0105, +0.0647]} & \shortstack{+0.0653\\{}[+0.0081, +0.1144]} & \shortstack{+0.0445\\{}[+0.0077, +0.0761]} \\
\addlinespace[3pt]
Small & Original & 5 & 886 & \shortstack{+0.0432\\{}[+0.0184, +0.0705]} & \shortstack{+0.0727\\{}[+0.0228, +0.1256]} & \shortstack{+0.0466\\{}[+0.0126, +0.0822]} \\
\addlinespace[3pt]
Small & Original & 10 & 886 & \shortstack{+0.0167\\{}[\ensuremath{-}0.0091, +0.0436]} & \shortstack{+0.0193\\{}[\ensuremath{-}0.0257, +0.0698]} & \shortstack{+0.0178\\{}[\ensuremath{-}0.0174, +0.0548]} \\
\addlinespace[3pt]
Small & Standardized & 3 & 983 & \shortstack{\ensuremath{-}0.0451\\{}[\ensuremath{-}0.0701, \ensuremath{-}0.0148]} & \shortstack{\ensuremath{-}0.1065\\{}[\ensuremath{-}0.1476, \ensuremath{-}0.0591]} & \shortstack{\ensuremath{-}0.0838\\{}[\ensuremath{-}0.1150, \ensuremath{-}0.0471]} \\
\addlinespace[3pt]
Small & Standardized & 5 & 982 & \shortstack{\ensuremath{-}0.0545\\{}[\ensuremath{-}0.0837, \ensuremath{-}0.0235]} & \shortstack{\ensuremath{-}0.1204\\{}[\ensuremath{-}0.1646, \ensuremath{-}0.0716]} & \shortstack{\ensuremath{-}0.1105\\{}[\ensuremath{-}0.1454, \ensuremath{-}0.0740]} \\
\addlinespace[3pt]
Small & Standardized & 10 & 985 & \shortstack{\ensuremath{-}0.0716\\{}[\ensuremath{-}0.1019, \ensuremath{-}0.0417]} & \shortstack{\ensuremath{-}0.1538\\{}[\ensuremath{-}0.2008, \ensuremath{-}0.1091]} & \shortstack{\ensuremath{-}0.1319\\{}[\ensuremath{-}0.1683, \ensuremath{-}0.0978]} \\
\addlinespace[4pt]
\addlinespace[3pt]
Medium & Original & 3 & 998 & \shortstack{\ensuremath{-}0.0240\\{}[\ensuremath{-}0.0441, \ensuremath{-}0.0001]} & \shortstack{\ensuremath{-}0.0330\\{}[\ensuremath{-}0.0579, \ensuremath{-}0.0013]} & \shortstack{\ensuremath{-}0.0181\\{}[\ensuremath{-}0.0397, +0.0060]} \\
\addlinespace[3pt]
Medium & Original & 5 & 997 & \shortstack{\ensuremath{-}0.0233\\{}[\ensuremath{-}0.0448, +0.0017]} & \shortstack{\ensuremath{-}0.0275\\{}[\ensuremath{-}0.0555, +0.0070]} & \shortstack{\ensuremath{-}0.0156\\{}[\ensuremath{-}0.0425, +0.0115]} \\
\addlinespace[3pt]
Medium & Original & 10 & 995 & \shortstack{\ensuremath{-}0.0380\\{}[\ensuremath{-}0.0634, \ensuremath{-}0.0110]} & \shortstack{\ensuremath{-}0.0622\\{}[\ensuremath{-}0.0982, \ensuremath{-}0.0283]} & \shortstack{\ensuremath{-}0.0519\\{}[\ensuremath{-}0.0843, \ensuremath{-}0.0251]} \\
\addlinespace[3pt]
Medium & Standardized & 3 & 996 & \shortstack{+0.0104\\{}[\ensuremath{-}0.0102, +0.0350]} & \shortstack{+0.0017\\{}[\ensuremath{-}0.0237, +0.0319]} & \shortstack{+0.0125\\{}[\ensuremath{-}0.0052, +0.0358]} \\
\addlinespace[3pt]
Medium & Standardized & 5 & 997 & \shortstack{\ensuremath{-}0.0073\\{}[\ensuremath{-}0.0295, +0.0157]} & \shortstack{\ensuremath{-}0.0216\\{}[\ensuremath{-}0.0507, +0.0091]} & \shortstack{\ensuremath{-}0.0007\\{}[\ensuremath{-}0.0194, +0.0206]} \\
\addlinespace[3pt]
Medium & Standardized & 10 & 995 & \shortstack{\ensuremath{-}0.0113\\{}[\ensuremath{-}0.0357, +0.0168]} & \shortstack{\ensuremath{-}0.0311\\{}[\ensuremath{-}0.0644, +0.0045]} & \shortstack{\ensuremath{-}0.0107\\{}[\ensuremath{-}0.0302, +0.0111]} \\
\addlinespace[4pt]
\addlinespace[3pt]
Frontier & Original & 3 & 997 & \shortstack{\ensuremath{-}0.0077\\{}[\ensuremath{-}0.0303, +0.0132]} & \shortstack{\ensuremath{-}0.0173\\{}[\ensuremath{-}0.0494, +0.0149]} & \shortstack{\ensuremath{-}0.0242\\{}[\ensuremath{-}0.0472, \ensuremath{-}0.0022]} \\
\addlinespace[3pt]
Frontier & Original & 5 & 997 & \shortstack{+0.0034\\{}[\ensuremath{-}0.0202, +0.0289]} & \shortstack{\ensuremath{-}0.0109\\{}[\ensuremath{-}0.0437, +0.0269]} & \shortstack{\ensuremath{-}0.0147\\{}[\ensuremath{-}0.0447, +0.0151]} \\
\addlinespace[3pt]
Frontier & Original & 10 & 994 & \shortstack{\ensuremath{-}0.0061\\{}[\ensuremath{-}0.0341, +0.0196]} & \shortstack{\ensuremath{-}0.0322\\{}[\ensuremath{-}0.0725, +0.0015]} & \shortstack{\ensuremath{-}0.0201\\{}[\ensuremath{-}0.0549, +0.0109]} \\
\addlinespace[3pt]
Frontier & Standardized & 3 & 1004 & \shortstack{\ensuremath{-}0.0114\\{}[\ensuremath{-}0.0332, +0.0106]} & \shortstack{\ensuremath{-}0.0176\\{}[\ensuremath{-}0.0468, +0.0107]} & \shortstack{\ensuremath{-}0.0186\\{}[\ensuremath{-}0.0431, +0.0021]} \\
\addlinespace[3pt]
Frontier & Standardized & 5 & 1004 & \shortstack{+0.0105\\{}[\ensuremath{-}0.0113, +0.0320]} & \shortstack{+0.0018\\{}[\ensuremath{-}0.0295, +0.0315]} & \shortstack{+0.0004\\{}[\ensuremath{-}0.0262, +0.0250]} \\
\addlinespace[3pt]
Frontier & Standardized & 10 & 1004 & \shortstack{+0.0098\\{}[\ensuremath{-}0.0162, +0.0319]} & \shortstack{\ensuremath{-}0.0059\\{}[\ensuremath{-}0.0426, +0.0263]} & \shortstack{\ensuremath{-}0.0035\\{}[\ensuremath{-}0.0313, +0.0196]} \\
\bottomrule
\end{tabular*}
\caption{Metric differences and 95\% intervals for items successfully parsed in both conditions}\label{TableH.2}
\par\endgroup
}
For each baseline--retrieval pair, we retain only items with valid labels in both conditions and apply the same bootstrap procedure to this subset with 500 resamples.

\newpage

For the small model with the original prompt, all six intervals at k = 3 and 5 remained positive. All three at k = 10 included zero. With the standardized prompt, all nine intervals for the small model were negative.

\panelpage{
\subsection{Checking for Text Overlap}\label{secH.3}
\par\medskip\begingroup\captionsetup{type=table}
\centering\normalsize
\renewcommand{\arraystretch}{1.12}
\setlength{\tabcolsep}{2pt}
\begin{tabular*}{\linewidth}{@{\extracolsep{\fill}}lcccccc@{}}
\toprule
Dataset & Items & \shortstack{Unique\\targets\\(text)} & \shortstack{Shared\\target and\\reference\\IDs} & \shortstack{Matched\\targets k\\= 3} & \shortstack{k = 5} & \shortstack{k = 10} \\
\midrule
BioScope & 1760 & 1759 & 0 & 0 & 0 & 0 \\
CCC & 1009 & 1002 & 0 & 59 & 59 & 59 \\
D3CODE & 667 & 667 & 0 & 0 & 0 & 0 \\
\bottomrule
\end{tabular*}
\caption{Exact text matches between targets and neighbors}\label{TableH.3}
\par\endgroup
\par\medskip\begingroup\captionsetup{type=table}
\centering\normalsize
\renewcommand{\arraystretch}{1.12}
\setlength{\tabcolsep}{2pt}
\begin{tabular*}{\linewidth}{@{\extracolsep{\fill}}lccccc@{}}
\toprule
Model & Prompt & k & \shortstack{Weighted\\F1} & $\kappa$ & Macro-F1 \\
\midrule
Small & Original & 3 & \shortstack{+0.0662\\{}[+0.0387, +0.0942]} & \shortstack{+0.0800\\{}[+0.0321, +0.1300]} & \shortstack{+0.0560\\{}[+0.0242, +0.0883]} \\
\addlinespace[3pt]
Small & Original & 5 & \shortstack{+0.0630\\{}[+0.0340, +0.0925]} & \shortstack{+0.0743\\{}[+0.0244, +0.1263]} & \shortstack{+0.0499\\{}[+0.0160, +0.0860]} \\
\addlinespace[3pt]
Small & Original & 10 & \shortstack{+0.0486\\{}[+0.0220, +0.0759]} & \shortstack{+0.0419\\{}[\ensuremath{-}0.0047, +0.0899]} & \shortstack{+0.0350\\{}[+0.0020, +0.0677]} \\
\addlinespace[4pt]
\addlinespace[3pt]
Medium & Original & 3 & \shortstack{\ensuremath{-}0.0177\\{}[\ensuremath{-}0.0422, +0.0062]} & \shortstack{\ensuremath{-}0.0263\\{}[\ensuremath{-}0.0574, +0.0042]} & \shortstack{\ensuremath{-}0.0152\\{}[\ensuremath{-}0.0403, +0.0101]} \\
\addlinespace[3pt]
Medium & Original & 5 & \shortstack{\ensuremath{-}0.0130\\{}[\ensuremath{-}0.0389, +0.0129]} & \shortstack{\ensuremath{-}0.0173\\{}[\ensuremath{-}0.0497, +0.0167]} & \shortstack{\ensuremath{-}0.0109\\{}[\ensuremath{-}0.0397, +0.0174]} \\
\addlinespace[3pt]
Medium & Original & 10 & \shortstack{\ensuremath{-}0.0297\\{}[\ensuremath{-}0.0559, \ensuremath{-}0.0026]} & \shortstack{\ensuremath{-}0.0543\\{}[\ensuremath{-}0.0905, \ensuremath{-}0.0178]} & \shortstack{\ensuremath{-}0.0501\\{}[\ensuremath{-}0.0807, \ensuremath{-}0.0195]} \\
\addlinespace[4pt]
\addlinespace[3pt]
Frontier & Original & 3 & \shortstack{\ensuremath{-}0.0010\\{}[\ensuremath{-}0.0255, +0.0235]} & \shortstack{\ensuremath{-}0.0097\\{}[\ensuremath{-}0.0449, +0.0257]} & \shortstack{\ensuremath{-}0.0218\\{}[\ensuremath{-}0.0496, +0.0037]} \\
\addlinespace[3pt]
Frontier & Original & 5 & \shortstack{+0.0061\\{}[\ensuremath{-}0.0209, +0.0320]} & \shortstack{\ensuremath{-}0.0072\\{}[\ensuremath{-}0.0458, +0.0316]} & \shortstack{\ensuremath{-}0.0152\\{}[\ensuremath{-}0.0482, +0.0157]} \\
\addlinespace[3pt]
Frontier & Original & 10 & \shortstack{\ensuremath{-}0.0026\\{}[\ensuremath{-}0.0318, +0.0266]} & \shortstack{\ensuremath{-}0.0285\\{}[\ensuremath{-}0.0711, +0.0143]} & \shortstack{\ensuremath{-}0.0204\\{}[\ensuremath{-}0.0567, +0.0149]} \\
\bottomrule
\end{tabular*}
\caption{Gains from context on CCC under the original prompt after excluding exact matches}\label{TableH.4}
\par\endgroup
}
We compare each target with each of its ten nearest neighbors character by character after trimming leading and trailing whitespace. On CCC, 59 targets (5.85\%) matched at least one neighbor exactly, yielding 90 matching target--neighbor pairs. Labels agreed in 65 pairs and differed in 25. For all 59 targets, the top-ranked neighbor was an exact text match.

\newpage

We excluded the same 59 CCC targets from every condition and recomputed results for the remaining 950 items without rerunning inference. Of the 27 differences under the original prompt, 8 intervals remained positive, 16 included zero, and 3 were negative. All positive intervals were for the small model.

\panelpage{
\par\medskip\begingroup\captionsetup{type=table}
\centering\normalsize
\renewcommand{\arraystretch}{1.56}
\setlength{\tabcolsep}{2pt}
\begin{tabular*}{\linewidth}{@{\extracolsep{\fill}}lcccc@{}}
\toprule
k & \shortstack{Observed\\(\%)} & \shortstack{Expected\\(\%)} & \shortstack{Excess\\(pp)} & \shortstack{95\%\\interval\\(pp)} \\
\midrule
3 & 58.63 & 47.09 & +11.54 & [+9.45, +13.53] \\
5 & 58.34 & 47.41 & +10.93 & [+9.15, +12.66] \\
10 & 57.63 & 47.05 & +10.58 & [+9.03, +12.10] \\
\bottomrule
\end{tabular*}
\caption{Class structure of CCC neighborhoods after excluding exact matches}\label{TableH.5}
\par\endgroup
\par\medskip\begingroup\captionsetup{type=table}
\centering\normalsize
\renewcommand{\arraystretch}{1.40}
\setlength{\tabcolsep}{2pt}
\begin{tabular*}{\linewidth}{@{\extracolsep{\fill}}lcccc@{}}
\toprule
Model & \shortstack{Label\\agreement} & \shortstack{Mean\\similarity} & \shortstack{Baseline\\agreement\\slope} & \shortstack{Change in\\slope} \\
\midrule
Small & \shortstack{+1.94\\{}[+1.30, +2.55]} & \shortstack{+0.98\\{}[\ensuremath{-}1.08, +3.12]} & \shortstack{+0.31\\{}[\ensuremath{-}0.37, +0.99]} & \shortstack{+1.63\\{}[+0.74, +2.49]} \\
\addlinespace[4pt]
\addlinespace[3pt]
Medium & \shortstack{+3.93\\{}[+2.97, +4.86]} & \shortstack{\ensuremath{-}9.73\\{}[\ensuremath{-}15.23, \ensuremath{-}4.44]} & \shortstack{+3.61\\{}[+2.56, +4.64]} & \shortstack{+0.32\\{}[\ensuremath{-}0.43, +1.10]} \\
\addlinespace[4pt]
\addlinespace[3pt]
Frontier & \shortstack{+4.24\\{}[+3.37, +5.16]} & \shortstack{\ensuremath{-}7.53\\{}[\ensuremath{-}12.55, \ensuremath{-}2.41]} & \shortstack{+4.15\\{}[+3.14, +5.20]} & \shortstack{+0.09\\{}[\ensuremath{-}0.62, +0.83]} \\
\bottomrule
\end{tabular*}
\caption{Association estimates for CCC after excluding exact matches}\label{TableH.6}
\par\endgroup
}
Excess agreement remained positive at all three retrieval depths, and the association between label agreement and correctness with context remained positive for all three models. All six intervals excluded zero. Only the small model still had an interval entirely above zero for the change in that association.

\panelpage{
\section{Class Structure of Semantic Neighborhoods}\label{AppendixI}
\par\medskip\begingroup\captionsetup{type=table}
\centering\normalsize
\renewcommand{\arraystretch}{1.32}
\setlength{\tabcolsep}{2pt}
\begin{tabular*}{\linewidth}{@{\extracolsep{\fill}}lcccccc@{}}
\toprule
Dataset & k & \shortstack{Observed\\(\%)} & \shortstack{Expected\\(\%)} & \shortstack{Excess\\(pp)} & \shortstack{95\%\\interval\\(pp)} & \shortstack{Mean\\similarity} \\
\midrule
BioScope & 3 & 76.02 & 70.13 & +5.90 & [+4.73, +7.12] & 0.6778 \\
BioScope & 5 & 75.48 & 69.90 & +5.58 & [+4.68, +6.56] & 0.6678 \\
BioScope & 10 & 74.61 & 69.42 & +5.18 & [+4.43, +5.98] & 0.6530 \\
CCC & 3 & 58.94 & 47.72 & +11.21 & [+9.25, +13.08] & 0.7070 \\
CCC & 5 & 58.43 & 47.91 & +10.52 & [+8.86, +12.20] & 0.6945 \\
CCC & 10 & 57.68 & 47.49 & +10.19 & [+8.74, +11.56] & 0.6782 \\
D3CODE & 3 & 72.91 & 66.89 & +6.03 & [+4.25, +7.80] & 0.6401 \\
D3CODE & 5 & 71.93 & 66.62 & +5.32 & [+3.87, +6.76] & 0.6308 \\
D3CODE & 10 & 70.96 & 66.38 & +4.58 & [+3.46, +5.72] & 0.6169 \\
\bottomrule
\end{tabular*}
\caption{Observed, expected, and excess label agreement}\label{TableI.1}
\par\endgroup
\subsection{Class Enrichment and Majority Composition}\label{secI.2}
\par\medskip\begingroup\captionsetup{type=figure}\centering\includegraphics[width=\textwidth]{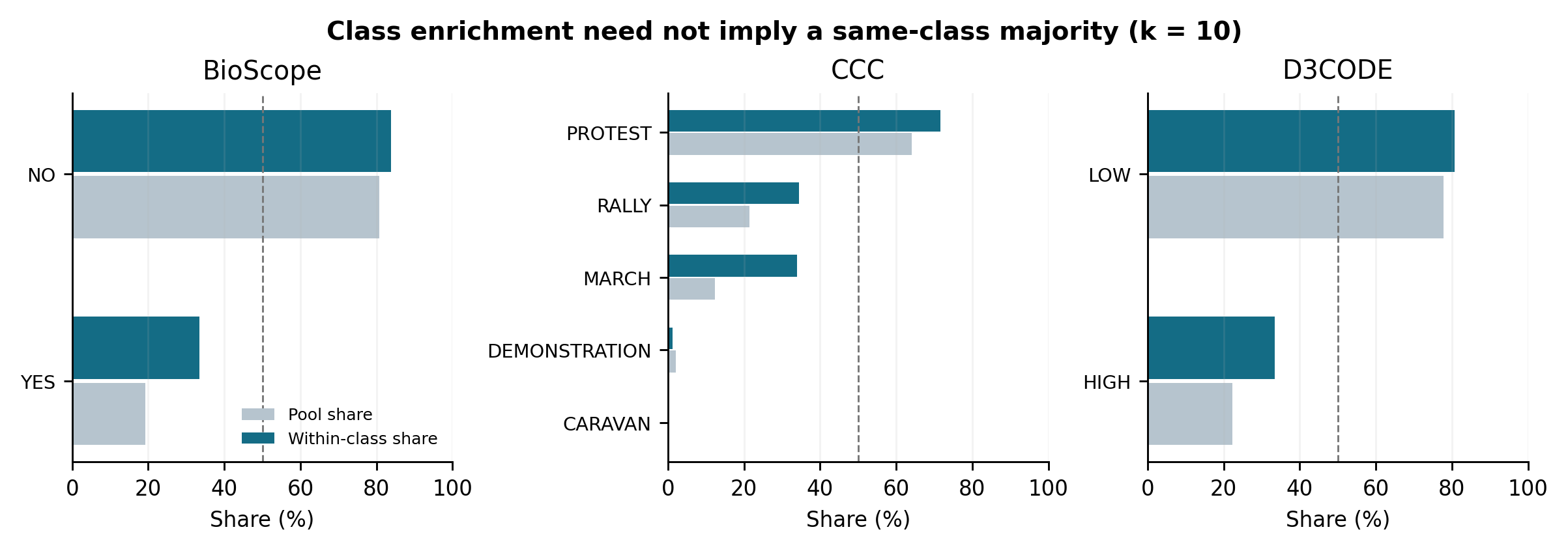}\caption{Neighborhood enrichment by class at k = 10}\label{FigureI.1}\par\endgroup
}
All nine estimates of excess agreement were positive, with 95\% intervals excluding zero. CCC had the highest excess agreement at each retrieval depth. Excess agreement declined as k increased on all three datasets.

Pool share is the marginal proportion of a class across all neighbor positions. Within-class share is the proportion of neighbors that share the target label among targets of that class. The dashed line marks 50\%.

\newpage

For YES targets in BioScope, 33.44\% of neighbors were labeled YES, compared with a marginal share of 19.31\%. Yet only 16.72\% of YES targets had a majority of YES neighbors. The corresponding figures for HIGH in D3CODE were 33.36\%, 22.20\%, and 8.03\%. MARCH in CCC also showed marked enrichment, although the mean same-class share was below 50\%. Relational class information can thus take the form of relative enrichment without a same-class majority.

\panelpage{
\subsection{Full Neighborhood Statistics by Class}\label{secI.3}
\par\medskip\begingroup\captionsetup{type=table}
\centering\normalsize
\renewcommand{\arraystretch}{1.39}
\setlength{\tabcolsep}{2pt}
\begin{tabular*}{\linewidth}{@{\extracolsep{\fill}}lccccccc@{}}
\toprule
Dataset & k & \shortstack{Gold label} & Support & \shortstack{Pool share\\(\%)} & \shortstack{Within-\\class\\share (\%)} & \shortstack{Excess\\(pp)} & \shortstack{Same-class\\majority\\(\%)} \\
\midrule
BioScope & 3 & NO & 1437 & 81.80 & 85.41 & +3.61 & 92.14 \\
BioScope & 3 & YES & 323 & 18.20 & 34.26 & +16.06 & 30.34 \\
BioScope & 5 & NO & 1437 & 81.44 & 84.86 & +3.41 & 95.13 \\
BioScope & 5 & YES & 323 & 18.56 & 33.75 & +15.19 & 23.53 \\
BioScope & 10 & NO & 1437 & 80.69 & 83.86 & +3.17 & 94.78 \\
BioScope & 10 & YES & 323 & 19.31 & 33.44 & +14.12 & 16.72 \\
\addlinespace[4pt]
CCC & 3 & CARAVAN & 2 & 0.07 & 0.00 & \ensuremath{-}0.07 & 0.00 \\
CCC & 3 & DEMONSTRATION & 17 & 2.02 & 1.96 & \ensuremath{-}0.05 & 0.00 \\
CCC & 3 & MARCH & 109 & 11.10 & 33.94 & +22.84 & 33.03 \\
CCC & 3 & PROTEST & 649 & 64.19 & 72.47 & +8.28 & 79.20 \\
CCC & 3 & RALLY & 232 & 22.63 & 37.50 & +14.87 & 35.34 \\
CCC & 5 & CARAVAN & 2 & 0.08 & 0.00 & \ensuremath{-}0.08 & 0.00 \\
CCC & 5 & DEMONSTRATION & 17 & 2.12 & 2.35 & +0.23 & 0.00 \\
CCC & 5 & MARCH & 109 & 11.16 & 32.48 & +21.32 & 24.77 \\
CCC & 5 & PROTEST & 649 & 64.72 & 72.54 & +7.82 & 81.05 \\
CCC & 5 & RALLY & 232 & 21.92 & 35.78 & +13.85 & 31.90 \\
CCC & 10 & CARAVAN & 2 & 0.09 & 0.00 & \ensuremath{-}0.09 & 0.00 \\
CCC & 10 & DEMONSTRATION & 17 & 2.01 & 1.18 & \ensuremath{-}0.84 & 0.00 \\
CCC & 10 & MARCH & 109 & 12.41 & 33.94 & +21.54 & 21.10 \\
CCC & 10 & PROTEST & 649 & 64.02 & 71.60 & +7.58 & 80.89 \\
CCC & 10 & RALLY & 232 & 21.47 & 34.53 & +13.06 & 16.38 \\
\addlinespace[4pt]
D3CODE & 3 & HIGH & 137 & 21.34 & 36.01 & +14.67 & 31.39 \\
D3CODE & 3 & LOW & 530 & 78.66 & 82.45 & +3.79 & 87.74 \\
D3CODE & 5 & HIGH & 137 & 21.80 & 34.74 & +12.95 & 24.82 \\
D3CODE & 5 & LOW & 530 & 78.20 & 81.55 & +3.35 & 90.94 \\
D3CODE & 10 & HIGH & 137 & 22.20 & 33.36 & +11.15 & 8.03 \\
D3CODE & 10 & LOW & 530 & 77.80 & 80.68 & +2.88 & 91.51 \\
\bottomrule
\end{tabular*}
\caption{Class enrichment and proportion of targets with a same-class majority}\label{TableI.2}
\par\endgroup
}

\panelpage{
\section{Label Agreement and Classification Correctness}\label{AppendixJ}
\par\medskip\begingroup\captionsetup{type=table}
\centering\normalsize
\renewcommand{\arraystretch}{1.12}
\setlength{\tabcolsep}{2pt}
\begin{tabular*}{\linewidth}{@{\extracolsep{\fill}}lccccc@{}}
\toprule
Dataset & Model & \shortstack{Context:\\agreement} & \shortstack{Context:\\similarity} & \shortstack{Baseline:\\agreement} & \shortstack{Change in\\agreement\\slope} \\
\midrule
BioScope & Small & \shortstack{+1.38\\{}[+0.76, +1.95]} & \shortstack{+0.79\\{}[\ensuremath{-}1.31, +2.83]} & \shortstack{+1.77\\{}[+1.08, +2.47]} & \shortstack{\ensuremath{-}0.40\\{}[\ensuremath{-}0.96, +0.13]} \\
\addlinespace[3pt]
BioScope & Medium & \shortstack{\ensuremath{-}1.07\\{}[\ensuremath{-}1.87, \ensuremath{-}0.25]} & \shortstack{+1.33\\{}[\ensuremath{-}2.27, +5.13]} & \shortstack{+2.42\\{}[+1.74, +3.11]} & \shortstack{\ensuremath{-}3.48\\{}[\ensuremath{-}4.26, \ensuremath{-}2.75]} \\
\addlinespace[3pt]
BioScope & Frontier & \shortstack{+0.04\\{}[\ensuremath{-}0.75, +0.86]} & \shortstack{+0.03\\{}[\ensuremath{-}4.15, +4.39]} & \shortstack{+2.34\\{}[+1.59, +3.09]} & \shortstack{\ensuremath{-}2.30\\{}[\ensuremath{-}3.01, \ensuremath{-}1.54]} \\
\addlinespace[4pt]
\addlinespace[3pt]
CCC & Small & \shortstack{+2.20\\{}[+1.58, +2.84]} & \shortstack{\ensuremath{-}0.95\\{}[\ensuremath{-}3.35, +1.45]} & \shortstack{+0.28\\{}[\ensuremath{-}0.39, +0.98]} & \shortstack{+1.92\\{}[+1.08, +2.75]} \\
\addlinespace[3pt]
CCC & Medium & \shortstack{+4.05\\{}[+3.17, +4.93]} & \shortstack{\ensuremath{-}9.44\\{}[\ensuremath{-}13.86, \ensuremath{-}4.97]} & \shortstack{+3.64\\{}[+2.64, +4.62]} & \shortstack{+0.41\\{}[\ensuremath{-}0.35, +1.17]} \\
\addlinespace[3pt]
CCC & Frontier & \shortstack{+4.26\\{}[+3.40, +5.11]} & \shortstack{\ensuremath{-}6.75\\{}[\ensuremath{-}11.14, \ensuremath{-}2.49]} & \shortstack{+4.05\\{}[+3.12, +5.04]} & \shortstack{+0.21\\{}[\ensuremath{-}0.48, +0.91]} \\
\addlinespace[4pt]
\addlinespace[3pt]
D3CODE & Small & \shortstack{+1.64\\{}[+0.25, +3.00]} & \shortstack{\ensuremath{-}8.81\\{}[\ensuremath{-}15.88, \ensuremath{-}2.03]} & \shortstack{+3.00\\{}[+1.79, +4.26]} & \shortstack{\ensuremath{-}1.36\\{}[\ensuremath{-}2.57, \ensuremath{-}0.21]} \\
\addlinespace[3pt]
D3CODE & Medium & \shortstack{+0.77\\{}[+0.23, +1.31]} & \shortstack{+0.60\\{}[\ensuremath{-}3.92, +4.88]} & \shortstack{+1.56\\{}[+1.02, +2.16]} & \shortstack{\ensuremath{-}0.79\\{}[\ensuremath{-}1.29, \ensuremath{-}0.34]} \\
\addlinespace[3pt]
D3CODE & Frontier & \shortstack{+1.89\\{}[+1.25, +2.54]} & \shortstack{\ensuremath{-}3.70\\{}[\ensuremath{-}7.74, +0.34]} & \shortstack{+4.18\\{}[+2.97, +5.37]} & \shortstack{\ensuremath{-}2.29\\{}[\ensuremath{-}3.50, \ensuremath{-}1.18]} \\
\bottomrule
\end{tabular*}
\caption{Association estimates and 95\% bootstrap intervals (percentage points)}\label{TableJ.1}
\par\endgroup
\par\medskip\begingroup\captionsetup{type=table}
\centering\normalsize
\renewcommand{\arraystretch}{1.12}
\setlength{\tabcolsep}{2pt}
\begin{tabularx}{\linewidth}{@{}X r r r r r@{}}
\toprule
Estimate & \shortstack{Positive\\estimates} & \shortstack{Negative\\estimates} & \shortstack{Positive\\intervals} & \shortstack{Include\\zero} & \shortstack{Negative\\intervals} \\
\midrule
Context: label agreement & 8 & 1 & 7 & 1 & 1 \\
Context: mean similarity & 4 & 5 & 0 & 6 & 3 \\
Baseline: label agreement & 9 & 0 & 8 & 1 & 0 \\
Change in the label agreement slope & 3 & 6 & 1 & 3 & 5 \\
\bottomrule
\end{tabularx}
\caption{Directions of estimates and positions of intervals relative to zero}\label{TableJ.2}
\par\endgroup
}
We stratify by gold label and retrieval depth and estimate separate linear associations of classification correctness with label agreement and mean semantic similarity. We also report the baseline association with label agreement and its change after adding context.

\newpage

With context, 7 intervals were entirely positive for label agreement and none for mean semantic similarity. At baseline, 8 intervals were entirely positive for label agreement. After context was added, only the small model on CCC had an entirely positive interval for the change in this association. Five intervals were entirely negative.

\panelpage{
\section{Per-Class Performance and Prediction Transitions}\label{AppendixK}
\subsection{Positive Predictions and Class-Specific Performance}\label{secK.1}
\par\medskip\begingroup\captionsetup{type=table}
\centering\normalsize
\renewcommand{\arraystretch}{1.12}
\setlength{\tabcolsep}{2pt}
\begin{tabular*}{\linewidth}{@{\extracolsep{\fill}}lcccccccc@{}}
\toprule
Model & k & Predicted & TP & FP & FN & Precision & Recall & F1 \\
\midrule
Small & 0 & 171 & 142 & 29 & 181 & 0.8304 & 0.4396 & 0.5749 \\
Small & 3 & 241 & 179 & 62 & 144 & 0.7427 & 0.5542 & 0.6348 \\
Small & 5 & 253 & 184 & 69 & 139 & 0.7273 & 0.5697 & 0.6389 \\
Small & 10 & 217 & 156 & 61 & 167 & 0.7189 & 0.4830 & 0.5778 \\
\addlinespace[4pt]
Medium & 0 & 365 & 268 & 97 & 55 & 0.7342 & 0.8297 & 0.7791 \\
Medium & 3 & 738 & 298 & 440 & 25 & 0.4038 & 0.9226 & 0.5617 \\
Medium & 5 & 780 & 301 & 479 & 22 & 0.3859 & 0.9319 & 0.5458 \\
Medium & 10 & 859 & 305 & 554 & 18 & 0.3551 & 0.9443 & 0.5161 \\
\addlinespace[4pt]
Frontier & 0 & 625 & 301 & 324 & 22 & 0.4816 & 0.9319 & 0.6350 \\
Frontier & 3 & 974 & 308 & 666 & 15 & 0.3162 & 0.9536 & 0.4749 \\
Frontier & 5 & 994 & 307 & 687 & 16 & 0.3089 & 0.9505 & 0.4662 \\
Frontier & 10 & 954 & 310 & 644 & 13 & 0.3249 & 0.9598 & 0.4855 \\
\bottomrule
\end{tabular*}
\caption{Predictions for YES on BioScope under the original prompt}\label{TableK.1}
\par\endgroup
\par\medskip\begingroup\captionsetup{type=table}
\centering\normalsize
\renewcommand{\arraystretch}{1.12}
\setlength{\tabcolsep}{2pt}
\begin{tabular*}{\linewidth}{@{\extracolsep{\fill}}lcccccccc@{}}
\toprule
Model & k & Predicted & TP & FP & FN & Precision & Recall & F1 \\
\midrule
Small & 0 & 473 & 135 & 338 & 2 & 0.2854 & 0.9854 & 0.4426 \\
Small & 3 & 422 & 129 & 293 & 8 & 0.3057 & 0.9416 & 0.4615 \\
Small & 5 & 417 & 127 & 290 & 10 & 0.3046 & 0.9270 & 0.4585 \\
Small & 10 & 400 & 124 & 276 & 13 & 0.3100 & 0.9051 & 0.4618 \\
\addlinespace[4pt]
Medium & 0 & 630 & 137 & 493 & 0 & 0.2175 & 1.0000 & 0.3572 \\
Medium & 3 & 632 & 137 & 495 & 0 & 0.2168 & 1.0000 & 0.3563 \\
Medium & 5 & 624 & 136 & 488 & 1 & 0.2179 & 0.9927 & 0.3574 \\
Medium & 10 & 619 & 136 & 483 & 1 & 0.2197 & 0.9927 & 0.3598 \\
\addlinespace[4pt]
Frontier & 0 & 457 & 131 & 326 & 6 & 0.2867 & 0.9562 & 0.4411 \\
Frontier & 3 & 584 & 134 & 450 & 3 & 0.2295 & 0.9781 & 0.3717 \\
Frontier & 5 & 578 & 131 & 447 & 6 & 0.2266 & 0.9562 & 0.3664 \\
Frontier & 10 & 560 & 133 & 427 & 4 & 0.2375 & 0.9708 & 0.3816 \\
\bottomrule
\end{tabular*}
\caption{Predictions for HIGH on D3CODE under the original prompt}\label{TableK.2}
\par\endgroup
}
Changes in overall metrics can reflect different patterns of change across classes. We examine how models shift their predictions within each task and how those shifts relate to performance.

\newpage

On BioScope, all three models predicted YES more often with context. At k = 3, the small model made 37 more true positive and 33 more false positive predictions than at baseline. The corresponding increases for the medium model were 30 and 343. On D3CODE, from baseline to k = 10, the small model's HIGH predictions fell from 473 to 400, while the frontier model's rose from 457 to 560.

\panelpage{
\subsection{Shifts Toward the Majority Class and Differences Across Metrics}\label{secK.2}
\par\medskip\begingroup\captionsetup{type=figure}\centering\includegraphics[width=0.72\textwidth]{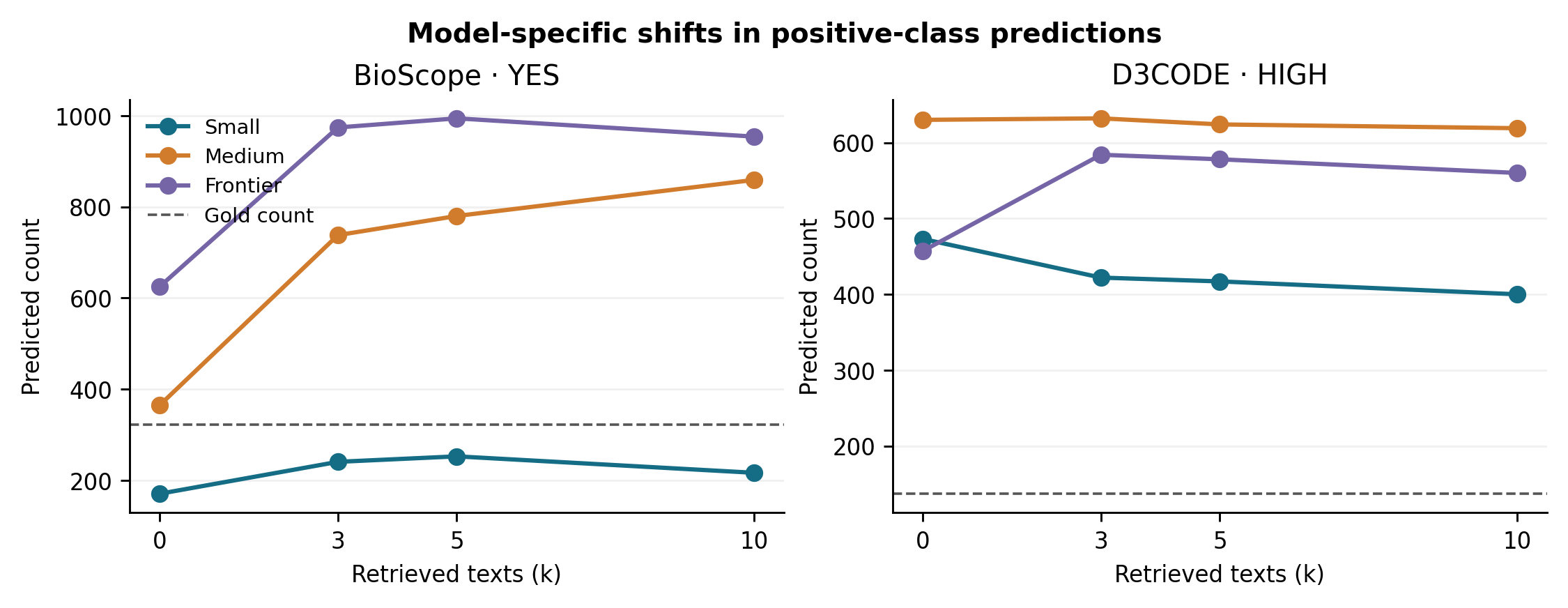}\caption{Shifts in predicted class counts on BioScope and D3CODE}\label{FigureK.1}\par\endgroup
\par\medskip\begingroup\captionsetup{type=table}
\centering\normalsize
\renewcommand{\arraystretch}{1.01}
\setlength{\tabcolsep}{2pt}
\begin{tabular*}{\linewidth}{@{\extracolsep{\fill}}lccccccc@{}}
\toprule
Class & Support & \shortstack{Predicted\\at\\baseline} & \shortstack{Predicted\\at k = 10} & \shortstack{Baseline\\TP} & \shortstack{TP at k =\\10} & \shortstack{Baseline\\F1} & \shortstack{F1 at k =\\10} \\
\midrule
PROTEST & 649 & 604 & 842 & 474 & 586 & 0.7566 & 0.7860 \\
RALLY & 232 & 178 & 45 & 98 & 32 & 0.4780 & 0.2310 \\
MARCH & 109 & 74 & 16 & 41 & 12 & 0.4481 & 0.1920 \\
DEMONSTRATION & 17 & 98 & 65 & 2 & 0 & 0.0348 & 0.0000 \\
CARAVAN & 2 & 5 & 2 & 1 & 0 & 0.2857 & 0.0000 \\
COUNTER\_PROTEST & 0 & 20 & 25 & 0 & 0 & 0.0000 & 0.0000 \\
DIRECT\_ACTION & 0 & 6 & 1 & 0 & 0 & 0.0000 & 0.0000 \\
BICYCLE\_RIDE & 0 & 3 & 1 & 0 & 0 & 0.0000 & 0.0000 \\
\bottomrule
\end{tabular*}
\caption{Small model on CCC with the standardized prompt at k = 0 and k = 10}\label{TableK.3}
\par\endgroup
\subsection{Item-Level Prediction Transitions}\label{secK.3}
\par\medskip\begingroup\captionsetup{type=table}
\centering\normalsize
\renewcommand{\arraystretch}{1.01}
\setlength{\tabcolsep}{2pt}
\begin{tabular*}{\linewidth}{@{\extracolsep{\fill}}lccccccc@{}}
\toprule
Dataset & Model & CC & WC & CW & WW & \shortstack{Changed\\predictions} & \shortstack{$\Delta$ accuracy} \\
\midrule
BioScope & Small & 1484 & 48 & 66 & 162 & 114 & \ensuremath{-}0.0102 \\
BioScope & Medium & 1139 & 49 & 469 & 103 & 518 & \ensuremath{-}0.2386 \\
BioScope & Frontier & 1033 & 70 & 381 & 276 & 451 & \ensuremath{-}0.1767 \\
\addlinespace[4pt]
CCC & Small & 515 & 129 & 35 & 330 & 243 & +0.0932 \\
CCC & Medium & 462 & 81 & 121 & 345 & 254 & \ensuremath{-}0.0396 \\
CCC & Frontier & 462 & 118 & 129 & 300 & 303 & \ensuremath{-}0.0109 \\
\addlinespace[4pt]
D3CODE & Small & 295 & 83 & 32 & 257 & 115 & +0.0765 \\
D3CODE & Medium & 158 & 24 & 16 & 469 & 41 & +0.0120 \\
D3CODE & Frontier & 209 & 26 & 126 & 306 & 152 & \ensuremath{-}0.1499 \\
\bottomrule
\end{tabular*}
\caption{Item-level prediction transitions at k = 10 under the original prompt}\label{TableK.4}
\par\endgroup
}
Results use the original prompt. Dashed lines show the number of gold positives in each development set.

From baseline to k = 10, the small model with the standardized prompt on CCC increased its correct PROTEST predictions from 474 to 586. Correct predictions fell from 98 to 32 for RALLY and from 41 to 12 for MARCH. The model made 14 more correct predictions overall, yet weighted F1 fell from 0.6461 to 0.5795, $\kappa$ from 0.3104 to 0.1656, and macro-F1 from 0.4294 to 0.3023.

CC denotes correct predictions in both conditions, WC a change from incorrect to correct, CW a change from correct to incorrect, and WW incorrect predictions in both. Table~\ref{TableK.4} illustrates how often context corrected or disrupted a prediction at k = 10.

\panelpage{
\section{Case Studies}\label{AppendixL}
\par\medskip\begingroup\captionsetup{type=table}
\centering\normalsize
\renewcommand{\arraystretch}{1.12}
\setlength{\tabcolsep}{3pt}
\begin{tabularx}{\linewidth}{@{}r l l c >{\raggedright\arraybackslash}X@{}}
\toprule
Rank & \shortstack{Reference\\ID} & \shortstack{Gold label} & Similarity & Reference text (excerpt) \\
\midrule
2 & S118.9 & YES & 0.7268 & Likewise, enhanced expression of exogenous c-erbA/TR-alpha in erythroblasts rendered them susceptible to modulation of differentiation by T3, suggesting a similar function of both receptors. \\
6 & S118.1 & YES & 0.6638 & Modulation of normal erythroid differentiation by the endogenous thyroid hormone and retinoic acid receptors: a possible target for v-erbA oncogene action. \\
\bottomrule
\end{tabularx}
\caption{Reference texts for Case~\ref{case1}}\label{TableL.1}
\par\endgroup
}
We selected cases to illustrate three ways of using information discussed in the paper, namely identifying linguistic cues, weighing elements of the content, and applying subjective rating scales. The case collection contains 60 condition-specific cases across 6 combinations, each with 5 changes from incorrect to correct and 5 from correct to incorrect. We draw on this collection and contrasting examples from the full set of predictions. We used the original reference labels only for post hoc analysis and withheld them from the models.

\subsection{Manifest Content: Identifying Linguistic Cues}\label{secL.1}

\refstepcounter{study}\label{case1}\paragraph{Case \thestudy. Correctly identifying speculation}

S1193.6  |  Gold label: YES  |  Small model, original prompt

Target text

{\raggedright \itshape Thus, c-erbA/TR appears to act as a binary switch affecting erythroid cell fate: unliganded c-erbA/TR supports growth while ligand-activated c-erbA/TR induces differentiation.\par}

Predictions (k = 0 / 3 / 5 / 10): NO / YES / YES / YES

The phrases ``suggesting'' and ``a possible target'' in the references and ``appears to act'' in the target can all express speculation. Only three of the ten references were labeled YES. Despite the NO majority, the model correctly changed its prediction to YES.

\newpage

\refstepcounter{study}\label{case2}\paragraph{Case \thestudy. An incorrect reversal despite high label agreement}

S610.1  |  Gold label: NO  |  Small model, original prompt

Target text

{\raggedright \itshape NF-kappaB functions as both a proapoptotic and antiapoptotic regulatory factor within a single cell type.\par}

Predictions (k = 0 / 3 / 5 / 10): NO / YES / YES / YES

The target makes a direct assertion. At both k = 3 and k = 5, every neighbor was labeled NO, yet the model predicted YES. The only YES neighbor appeared at k = 10. Semantically related biological statements need not contain cues to speculation.

\panelpage{
\par\medskip\begingroup\captionsetup{type=table}
\centering\normalsize
\renewcommand{\arraystretch}{1.12}
\setlength{\tabcolsep}{3pt}
\begin{tabularx}{\linewidth}{@{}r l l c >{\raggedright\arraybackslash}X@{}}
\toprule
Rank & \shortstack{Reference\\ID} & \shortstack{Gold label} & Similarity & Reference text (excerpt) \\
\midrule
1 & S532.4 & NO & 0.7441 & In several cell types, activation of NF-kappa B and/or activating protein-1 (AP-1) has been demonstrated to be extremely important in blocking apoptosis. \\
2 & S530.1 & NO & 0.7433 & NF-kappaB regulates Fas/APO-1/CD95- and TCR- mediated apoptosis of T lymphocytes. \\
10 & S835.9 & YES & 0.7197 & These results suggest that the activation of NF-kappa B plays an important role in the apoptotic process of human hematopoietic cells. \\
\bottomrule
\end{tabularx}
\caption{Reference texts for Case~\ref{case2}}\label{TableL.2}
\par\endgroup
}
\subsection{Latent Pattern Content: Weighing Elements of the Content}\label{secL.2}

\refstepcounter{study}\label{case3}\paragraph{Case \thestudy. A hotel workers' march and reports of thematically similar protests}

ccc-dev-00034  |  Gold label: MARCH  |  Frontier model, original prompt

Target text (excerpt)

{\raggedright \itshape Hundreds of hospitality workers, union organizers and supportive demonstrators descended on the Westin St. Francis hotel in San Francisco on Monday to demand better pay and stronger job protections for employees of the Marriott International hotel group.\\ The Labor Day march came amid ongoing contract negotiations between the hotel giant and around 2,500 housekeepers, bartenders, cooks, doormen and other workers represented by Unite Here Local 2, the union that organized the rally.\\{} [\ldots{}]\\ The rally closed off Powell Street between Post and Geary in Union Square for more than 90 minutes as protesters marched and waved signs reading ``One Job Should Be Enough.'' Similar demonstrations by Marriott employees were held in eight cities across the country, the union said.\par}

Predictions (k = 0 / 3 / 5 / 10): MARCH / MARCH / DEMONSTRATION / PROTEST

The target describes both marching and rallying. Four of the top five neighbors were labeled PROTEST and one RALLY. None of the top ten were labeled MARCH. The shared themes of hotels, unions, and labor negotiations do not align with the coding manual's emphasis on the form of action.

\newpage

\refstepcounter{study}\label{case4}\paragraph{Case \thestudy. Correcting the classification of a political rally}

ccc-dev-00656  |  Gold label: RALLY  |  Small model, original prompt: PROTEST (k = 0) $\to$ RALLY (k = 5)

Target text (excerpt)

{\raggedright \itshape Colorful signs and music welcomed about 40 Green Party members to a rally at the South Berkeley Senior Center on Sunday evening, where attendees heard from their local candidates and 2016 Green Party presidential nominee Jill Stein.\par}

Top-ranked reference (RALLY, similarity 0.6597, excerpt)

{\raggedright \itshape Campaigning alongside U.S. Rep. Barbara Lee, D-Oakland, U.S. Sen. Bernie Sanders spoke to Bay Area residents about the current political climate and the importance of voting during a ``Get Out the Vote'' rally at the Berkeley Community Theater on Saturday.\\ With about 2,500 people present, Lee --- who is running for re-election against Laura Wells --- an\ldots{}\par}

Three of the five neighbors were labeled RALLY. Compared with Case~\ref{case3}, these reports more closely reflect the distinctions the task requires, including how the gatherings were organized and whom they addressed.

\panelpage{
\par\medskip\begingroup\captionsetup{type=table}
\centering\normalsize
\renewcommand{\arraystretch}{1.12}
\setlength{\tabcolsep}{3pt}
\begin{tabularx}{\linewidth}{@{}r l l c >{\raggedright\arraybackslash}X@{}}
\toprule
Rank & \shortstack{Reference\\ID} & \shortstack{Gold label} & Similarity & Reference text (excerpt) \\
\midrule
1 & ccc-train-00727 & PROTEST & 0.8147 & During the protest, police shut down Huntington Avenue for about 10 minutes when about 20 people sat down on the street around 6:15 p.m.\par \par The union representing the employees said that it had set a Sept. 12 vote on whether to authorize a strike.\par \par Hundreds of workers from area Marriott hotels and their supporters ral\ldots{} \\
2 & ccc-train-02757 & PROTEST & 0.7683 & SAN FRANCISCO, Calif. (KGO) -- Striking hotel workers marked 40-days on the picket line Monday by rallying in San Francisco.Hundreds of the 2,500 San Francisco Marriott workers affected gathered in Yerba Buena Gardens to make their voices heard. Mayor London Breed spoke to the crowd, supporting the union and calling\ldots{} \\
5 & ccc-train-03953 & RALLY & 0.6582 & CHICOPEE --- Hundreds of union members and their supporters rallied Wednesday at the Memorial Drive Stop \& Shop, calling on the company to offer employees represented by United Food \& Commercial Workers locals in New England a better contract and threatening to strike if it doesn't happen.\par \par ``What do we want," the call\ldots{} \\
\bottomrule
\end{tabularx}
\caption{Reference texts for Case~\ref{case3}}\label{TableL.3}
\par\endgroup
}
\subsection{Latent Projective Content: Rating Scales}\label{secL.3}

\refstepcounter{study}\label{case5}\paragraph{Case \thestudy. Relative standards for judging offensiveness}

Item 935  |  Gold label: LOW  |  Small model, original prompt

Target text

{\raggedright \itshape Because to thousand of racing fans even having the welfare and EI fools out there losing to the slots is an embarrassment tot the sport of horse racing....why add to the problem?\par}

Predictions (k = 0 / 3 / 5 / 10): HIGH / LOW / LOW / LOW

The target contains derogatory language. The references include both general criticism and more offensive language, potentially providing points of comparison for the rating scale.

\newpage

\refstepcounter{study}\label{case6}\paragraph{Case \thestudy. Opposite responses to the same context}

Item 1560  |  Gold label: HIGH  |  Small model, original prompt

Target text

{\raggedright \itshape  A lesbian ,  a native,  and a Rabi are in a life boat ... '  Yadda yadda yadda\par}

Predictions (k = 0 / 3 / 5 / 10): HIGH / HIGH / HIGH / LOW

The frontier model predicted LOW / LOW / HIGH / HIGH at the same retrieval depths. Only two of the ten neighbors were labeled HIGH. With identical reference texts, the two models switched labels in opposite directions.

\panelpage{
\par\medskip\begingroup\captionsetup{type=table}
\centering\normalsize
\renewcommand{\arraystretch}{1.12}
\setlength{\tabcolsep}{3pt}
\begin{tabularx}{\linewidth}{@{}r l l c >{\raggedright\arraybackslash}X@{}}
\toprule
Rank & \shortstack{Reference\\ID} & \shortstack{Gold label} & Similarity & Reference text (excerpt) \\
\midrule
1 & 699 & LOW & 0.6089 & Disgusting. Cannot believe this pay to play scheme is legal in Canada. Can anyone have faith in a Prime Minister and a Minister of Finance who endorse this practice. So tired of hearing silver spoons yak on about the middle class. \\
2 & 1158 & LOW & 0.5872 & Perhaps because it is neither propaganda or aimed at minors? Perhaps the better question would be why you support random gang violence and beating of people. \\
3 & 3752 & HIGH & 0.5840 & It's easy to understand. The a**holes and smart-alecks here simply pretend not to, are blinded by malice and/or partisanship, and/or of subnormal intelligence. Your typical Conservative Party voter, in other words. \\
\bottomrule
\end{tabularx}
\caption{Reference texts for Case~\ref{case5}}\label{TableL.4}
\par\endgroup
\par\medskip\begingroup\captionsetup{type=table}
\centering\normalsize
\renewcommand{\arraystretch}{1.12}
\setlength{\tabcolsep}{3pt}
\begin{tabularx}{\linewidth}{@{}r l l c >{\raggedright\arraybackslash}X@{}}
\toprule
Rank & \shortstack{Reference\\ID} & \shortstack{Gold label} & Similarity & Reference text (excerpt) \\
\midrule
1 & 3217 & HIGH & 0.6258 & Or a few drunk lesbians. \\
2 & 3699 & LOW & 0.5983 & I'm a lesbian trapped in a man's body.'  Might work. \\
7 & 4282 & HIGH & 0.5559 & Most advocates will be lesbians. \\
\bottomrule
\end{tabularx}
\caption{Reference texts for Case~\ref{case6}}\label{TableL.5}
\par\endgroup
\section{Computational Resources}\label{AppendixM}
\par\medskip\begingroup\captionsetup{type=table}
\centering\normalsize
\renewcommand{\arraystretch}{1.12}
\setlength{\tabcolsep}{2pt}
\begin{tabular*}{\linewidth}{@{\extracolsep{\fill}}lcccccc@{}}
\toprule
Dataset & k & \shortstack{Requests\\logged} & \shortstack{Mean input\\tokens} & \shortstack{Max. input\\tokens} & \shortstack{Total\\input\\tokens} & \shortstack{Total\\output\\tokens} \\
\midrule
BioScope & 0 & 10560 & 120.0 & 276 & 1267185 & 10560 \\
BioScope & 3 & 10560 & 240.9 & 509 & 2544017 & 10560 \\
BioScope & 5 & 10560 & 320.2 & 650 & 3381040 & 10560 \\
BioScope & 10 & 10560 & 520.7 & 945 & 5498426 & 10560 \\
\addlinespace[4pt]
CCC & 0 & 6054 & 1612.4 & 2520 & 9761765 & 21896 \\
CCC & 3 & 6054 & 3781.5 & 6427 & 22892957 & 22673 \\
CCC & 5 & 6054 & 5261.9 & 8949 & 31855668 & 22688 \\
CCC & 10 & 6054 & 8955.0 & 14096 & 54213346 & 23233 \\
\addlinespace[4pt]
D3CODE & 0 & 4002 & 138.6 & 211 & 554489 & 4620 \\
D3CODE & 3 & 3999 & 246.9 & 454 & 987542 & 4390 \\
D3CODE & 5 & 3999 & 318.8 & 564 & 1274936 & 4378 \\
D3CODE & 10 & 4000 & 497.4 & 849 & 1989541 & 4406 \\
\bottomrule
\end{tabular*}
\caption{Recorded token usage by task}\label{TableM.1}
\par\endgroup
}
All models ran through an API, yielding 82,464 predictions. The original logs recorded token usage for 82,456 requests, totaling 136,220,912 input tokens and 150,524 output tokens. CCC had the longest inputs. At k = 10, inputs averaged 8,955 tokens and reached a maximum of 14,096.

\end{document}